\documentclass[a4paper,fleqn]{cas-dc}
\usepackage[utf8]{inputenc}

\usepackage[numbers]{natbib}

\usepackage{caption}
\usepackage{subcaption}
\usepackage{subfiles}

\def\tsc#1{\csdef{#1}{\textsc{\lowercase{#1}}\xspace}}
\tsc{WGM}
\tsc{QE}

\newtheorem{theorem}{Theorem}
\newtheorem{lemma}{Lemma}
\newproof{pf}{Proof}
\newproof{pot}{Proof of Theorem \ref{thm}}

\newtheorem{definition}{Definition}
\newtheorem{remark}{Remark}

\newcommand{\capfont}{\small}
\newcommand{\caplabel}[1]{\textbf{#1}}

\newcommand{\minifigcaption}[2]{
  \refstepcounter{figure}\label{#1}
  \parbox{\linewidth}{\capfont\caplabel{Figure~\thefigure:}~#2}}
\newcommand{\minitabcaption}[2]{%
  \refstepcounter{table}\label{#1}%
  \parbox{\linewidth}{\capfont\caplabel{Table~\thetable}\\#2}}

\begin{document}
\let\WriteBookmarks\relax
\def\floatpagepagefraction{1}
\def\textpagefraction{.001}

\shorttitle{}    

\shortauthors{R. Terunuma et~al.} 

\title [mode = title]{Stealthy Control: Semi-autonomous Motion Navigation for
Rigid-body Networks on $SE(3)$} 

\author[1]{R. Terunuma}[orcid=0009-0009-1252-0592]
\ead{terunuma@hfg.sc.e.titech.ac.jp}
\credit{Conceptualization, Methodology, Formal analysis, Software, 
Investigation, Validation, Visualization, Writing – original draft, 
Writing – review \& editing}

\affiliation[1]{organization={Department of Systems and Control Engineering, 
                Institute of Science Tokyo},
                addressline={Ookayama 2-12-1}, 
                city={Meguro},
                postcode={152-8550}, 
                state={Tokyo},
                country={Japan}}
\affiliation[2]{organization={National Institute of Informatics},
            addressline={Kashiwanoha 6-2-3}, 
            city={Kashiwa},
            postcode={277-0882}, 
            state={Chiba},
            country={Japan}}
\affiliation[3]{organization={Cnr-Istituto di Elettronica e di Ingegneria dell’Informazione e delle Telecomunicazioni (CNR-IEIIT)},
            addressline={Corso Duca degli Abruzzi 24}, 
            city={Torino},
            postcode={10129}, 
            state={TO},
            country={Italy}}

\author[2]{Y. Onishi}
\credit{Methodology, Formal analysis, Writing – review \& editing}
\author[1]{Y. Monden}
\ead{monden@hfg.sc.e.titech.ac.jp}
\credit{Software, Validation, Writing – review \& editing}
\author[3]{M. Mammarella}
\ead{martina.mammarella@cnr.it}
\credit{Methodology, Formal analysis, Writing – review \& editing}
\author[1]{T. Hatanaka}
\ead{hatanaka@sc.e.titech.ac.jp}
\credit{Project administration, Conceptualization, Formal analysis, 
Writing – review \& editing}
\author[3]{F. Dabbene}
\ead{fabrizio.dabbene@cnr.it}
\credit{Supervision, Funding acquisition, Methodology, Writing – review \& editing}

\begin{abstract}
This paper presents a novel semi-autonomous control framework, called stealthy control, for human-robot interaction in multi-robot systems. 
While fully autonomous multi-robot systems remain limited in dynamic and unstructured environments, 
semi-autonomous approaches that leverage the flexible reasoning and situational awareness of a human operator can substantially improve task performance.
In stealthy control, a human operator navigates the average pose of the robots,
and the robots autonomously coordinate overall motion to keep this average pose invariant, 
thereby decoupling the human's navigation intent from the individual robots' motions.
This study applies the Karcher mean as the average attitude, 
and derives the condition for stealthy control on the special orthogonal group $SO(3)$ from the requirement that the Karcher mean remains invariant
with respect to the autonomous inputs.
The resulting rotational framework is then combined with translational motion, 
extending stealthy control to rigid-body motion on the special Euclidean group $SE(3)$ and unifying translation and rotation within a single framework.
The effectiveness of the proposed approach is demonstrated through 
two human-in-the-loop simulations combining navigation with coverage control and
obstacle avoidance, respectively.
\end{abstract}


\maketitle


\section{Introduction}
Multi-robot systems (MRSs)
have gained a lot of attention as they enable faster and more efficient task execution compared to a single robot.
MRSs offer enhanced robustness, scalability, and the ability to tackle tasks that exceed the capability of any individual robot.
Such systems have been applied to a wide range of tasks, including aerial transportation \citep{Sun:2025, Nicola:2025}, construction assembly \citep{Hartmann:2023}, and environmental monitoring \citep{Monden:2026}.
Despite these advances, fully autonomous MRSs still struggle to adapt in dynamic and unstructured environments, 
where the situation may change in ways that are difficult to anticipate beforehand.
In such settings, human involvement can substantially improve task performance, 
as humans 
bring a level of flexible reasoning and situational awareness that autonomous systems have yet to match.
One promising approach is the semi-autonomous framework, in which a human operator provides high-level decision-making while the robots retain autonomy in executing their assigned low-level tasks \citep{Music:2017}.

\subsection{Motivations}
In the design of such semi-autonomous systems, 
how the robot interacts with the human operator becomes a central concern.
Indeed, human-robot interaction has attracted considerable attention, 
as robots are increasingly expected to operate in collaboration with human operators rather than fully autonomously \citep{Hatanaka:2023}.
Representative examples include bilateral teleoperation
\citep{Hokayem:2006,Nuno:2011},
in which the operator commands a remote robot while receiving feedback from it.
On the other hand, visual feedback alone has been shown to support effective operation in tasks where force feedback is unavailable or unnecessary, 
such as remote exploration and manipulation \citep{Stotko:2019, Daniel:2019}.
However, since the operator relies on what is visually presented, 
robot motions that the operator did not command, 
such as those generated by autonomy, 
may appear unexpected and interfere with the operator's perception and decision-making.

This challenge is further amplified in human-multi-robot interaction, where a human operator supervises or collaborates with multiple robots.
This setting raises the question of how the operator can influence the collective behavior without commanding each robot individually.
A common approach is to let the operator act on a small number of variables rather than on every robot.
In the leader-follower paradigm, the human commands one or a few designated leaders, 
while the remaining robots follow through consensus laws \citep{Franchi:2012, Saeidi:2017}.
Alternatively, the operator commands a low-dimensional quantity, such as 
an abstract task variable \citep{Li:2019}, 
a formation \citep{Liu:2024}, or
a spatial distribution \citep{Meyer:2024}.
The robots then autonomously determine their individual motions 
while following the commanded quantity.
Such formulations greatly reduce the operator's cognitive load while preserving high-level influence over the robots.
However, the robots typically need to perform additional autonomous tasks
alongside realizing the manual command.
The resulting autonomous motions also change the collective behavior that
the operator observes, making it difficult for the operator to distinguish
the effect of their own command from that of autonomy.

\subsection{Concept of stealthy control}
To tackle the issues discussed above,
\citep{Hatanaka:2023} addressed multi-robot navigation based on a distributed architecture,
in which a human operator visually perceives and guides the robots toward desired references.
This work modeled the human as a passivity-short system and established convergence under the resulting feedback interconnection, 
but was restricted to translational motion in two dimensions.
The framework was subsequently extended to three-dimensional translation \citep{Hatanaka:2024}, 
although orientation was still treated separately from position.
More recently, \cite{Terunuma:2025} established the framework called stealthy control, 
which decouples the average motion of the robots from their individual motions, 
allowing the human operator to command the average while the robots autonomously execute their coverage task.
While \cite{Terunuma:2026} applied stealthy control to the rotational motion of rigid bodies, the average attitude was represented as a heading direction vector.

Redundancy in robotic systems has been widely exploited 
to execute secondary objectives without disturbing the primary controlled quantity.
For a single manipulator, when the number of joints exceeds the dimension of the primary task, 
the resulting null space can be used to pursue secondary objectives, such as joint-limit avoidance, 
obstacle avoidance, or manipulability optimization \citep{Nakamura:1987, Fiore:2023, Morton:2025}.
In the null-space-based behavioral control \citep{Antonelli:2008},
lower-priority tasks are projected onto the null space of
higher-priority ones, and in cluster-space control \citep{Kitts:2009},
an operator pilots a robot cluster through variables describing its
collective pose and shape.
\cite{Belta:2004} controlled an abstract state of a
robot group, consisting of its pose and shape, using minimum-norm
inputs that exclude motions in the null space of the abstraction's
Jacobian.
A similar idea underlies the cooperative teleoperation framework
\citep{Lee:2005, Lee:2005b}, where the motion of multiple follower robots
is decomposed into their overall motion, commanded by the human
operator through a single leader robot, and their internal motion,
controlled locally to maintain secure grasping.
Building on these idea, \cite{Terunuma:2025} applied a similar decomposition to rigid-body networks, 
where the average motion of the rigid bodies is commanded by the human operator while their individual motions autonomously execute coverage and obstacle avoidance. 
In contrast to~\cite{Belta:2004}, which excludes the null-space
motions, stealthy control actively exploits them for autonomous tasks
that remain imperceptible to the human operator.

Existing stealthy control \citep{Terunuma:2025, Terunuma:2026} characterize shared orientation through averaged heading vectors, 
leaving rotations about the heading direction unresolved. 
This paper develops a unified formulation of stealthy control on $SE(3)$,
jointly representing rigid-body positions and full three-dimensional attitudes. 
By integrating translation and rotation within a common geometric framework, 
the proposed approach extends the treatment of shared orientation to collective pose, 
capturing all six rigid-body degrees of freedom.

\subsection{Main contribution}
This paper proposes a stealthy control for rigid-body motion on $SE(3)$,
unifying translation and rotation within a single, geometrically consistent formulation. 
We consider the scenario 
where a human operator and a group of rigid bodies form a cyber-physical-human system.
In this system, the human visually perceives and commands the average position and attitude through an interface, 
and the command is propagated to the individual rigid bodies, 
whose information is in turn compressed into the average.
We apply stealthy control to this scenario, decoupling the autonomous motion of the rigid bodies from what the human operator perceives, 
so that their individual motions remain imperceptible to the operator.
In particular, we extend the framework to $SE(3)$, unifying translation and orientation within a single formulation.
The effectiveness of the proposed approach is demonstrated through simulations.

The main contributions of this paper are summarized as follows:
\begin{itemize}
    \item We formulate stealthy control that treats the collective orientation as an element of $SO(3)$ and 
    defines shared attitude through the Karcher mean.
    This allows a rigorous representation, 
    without reducing it to a direction vector as in the conventional approach.
    \item We further unify stealthy control for rotational and translational motion into a single formulation on $SE(3)$.
    This enables the human's command to be distributed consistently across position and attitude.
\end{itemize}

\subsection{Paper outline}
The remainder of this paper is structured as follows.
Section~\ref{sec:problem_settings} describes the problem settings, including the notion of stealthy control and the Karcher mean.
Section~\ref{sec:method} presents the proposed stealthy control on $SE(3)$.
Sections~\ref{sec:application1} and~\ref{sec:application2} present
applications of the proposed framework.
Section~\ref{sec:conclusion} concludes the paper.

We denote by $0_n$ and $1_n$ the zero and ones vectors in $\mathbb{R}^n$,
respectively, by $O_{n\times m}$ the $n\times m$ zero matrix,
by $O_n$ the $n\times n$ zero matrix,
and by $I_n$ the $n\times n$ identity matrix.
For a block matrix $A\in\mathbb{R}^{mn\times ln}$ partitioned into $n\times n$ blocks of size $m\times l$, 
we denote by $[A]_{(i,j)}\in\mathbb{R}^{m\times l}$ its $(i,j)$-th block.
With $\wedge$ and $\vee$ we denote the wedge and vee operators, respectively.
Let $\exp: \mathfrak{so}(3) \to SO(3)$ denote the exponential map, which maps an element of the Lie algebra $\mathfrak{so}(3)$ to its corresponding rotation matrix, and $\log: SO(3) \to \mathfrak{so}(3)$ denote its inverse, the logarithm map.
$\|\cdot\|$ denotes the Euclidean norm.
The subscripts $(\cdot)_x$, $(\cdot)_y$, and $(\cdot)_z$ denote the $x$-, 
$y$-, and $z$-components of a vector, respectively.
The vector $\mathrm{e}_k \in \mathbb{R}^3$ denotes the $k$-th standard basis vector.

\begin{figure}
    \begin{center}
        \includegraphics[width=0.9\columnwidth]{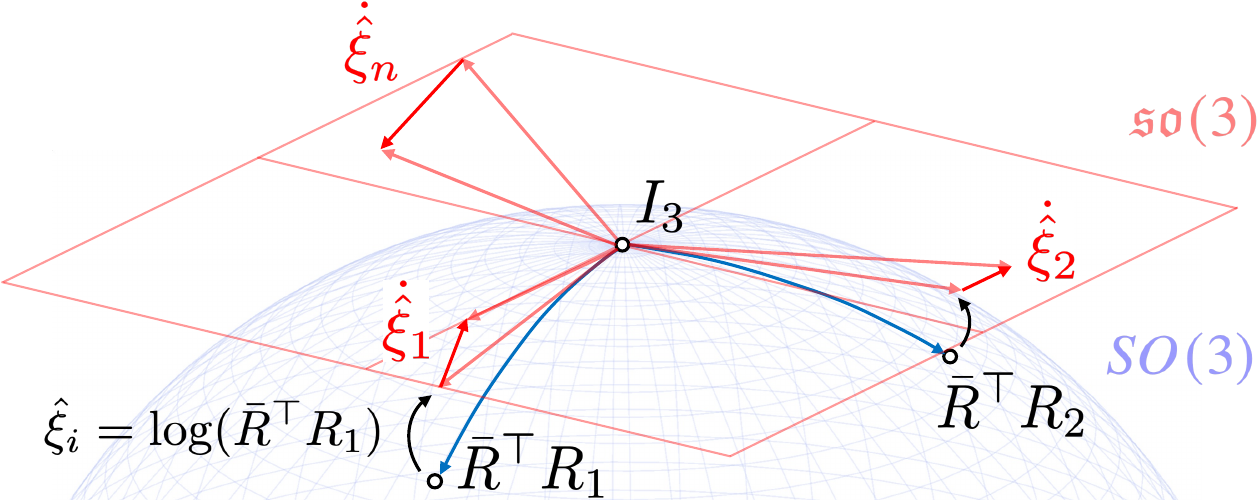}
        \caption{Representation of the time derivative of (\ref{eqn:karcher_mean_condition_so3}).
        The relative attitude $\bar{R}^\top R_i$ is represented as a point on $SO(3)$, 
        and mapped on the tangent space at the identity $I_3$, namely $\mathfrak{so}(3)$.}
        \label{fig:stealth_condition}
    \end{center}
\end{figure}

\section{Problem settings}
\label{sec:problem_settings}
This section provides the problem settings used throughout this paper. 
We first introduce the Karcher mean and present the necessary condition for it to be a local minimum.
Next, we introduce the concept of stealthy control, which plays a central role in this paper.
Finally, we formulate the rigid-body dynamics and the navigation objective under stealthy control.

\subsection{Karcher mean of rotation matrices}
In this paper, the average attitude of the rigid bodies, which serves as
the attitude output in stealthy control, is defined as the Karcher
mean \citep{Karcher:1977} of their rotation matrices. 
This subsection briefly reviews its definition and properties.

The Karcher mean of rotation matrices is defined as a local minimizer of the following optimization problem:
\begin{align}
    \min_{Q\in SO(3)} \sum_{i\in\mathcal{N}} \rho^2(Q, R_i),
    \label{eq:bar_R}
\end{align}
where $\rho(Q, R_i)$ is the geodesic distance between $Q$ and $R_i$ on $SO(3)$, given by
\begin{align*}
    \rho(Q, R_i) & = \|\log(Q^\top R_i)^\vee\|.
\end{align*}
The Karcher mean $\bar{R}$ given by (\ref{eq:bar_R}) can be computed using an iterative algorithm \citep{Manton:2004}, which converges to a local minimum of the optimization problem.
As shown in \cite{Karcher:1977} and \cite{Moakher:2002}, the necessary condition for $\bar{R}$ to be a local minimum is given by
\begin{align*}
    \sum_{i\in\mathcal{N}} \log_{\bar{R}}(R_i) = \bar{R}\sum_{i\in\mathcal{N}}\log(\bar{R}^\top R_i) = O_{3},
\end{align*}
where $\log_{\bar{R}}(R_i) := \bar{R}\log(\bar{R}^\top R_i)$ denotes
the logarithm map at $\bar{R}$. 
This condition is equivalent to 
\begin{align}
    \sum_{i\in\mathcal{N}}\log(\bar{R}^\top R_i) = \sum_{i\in\mathcal{N}}\hat\xi_i = O_{3},
    \label{eqn:karcher_mean_condition_so3}
\end{align}
where $\hat\xi_i:=\log(\bar{R}^\top R_i)\in\mathfrak{so}(3)$.
Geometrically, (\ref{eqn:karcher_mean_condition_so3}) means that the tangent vectors
$\xi_i$, which point from the identity $I_3$ toward each $\bar{R}^\top R_i$
sum to zero, as illustrated in Fig.~\ref{fig:stealth_condition}.
We utilize the condition (\ref{eqn:karcher_mean_condition_so3}) to design the stealthy control on $\mathfrak{so}(3)$ in the following section.

Note that the mean is unique when all the rotations lie in a geodesic ball
of radius $\pi/2$, i.e., there exists $Q \in SO(3)$ such that
\begin{align}
    \rho(Q, R_i) < \frac{\pi}{2} \quad \forall i \in \mathcal{N}.
    \label{eqn:karcher_condition}
\end{align}
Under this condition, \cite{Karcher:1977} showed that
\eqref{eqn:karcher_mean_condition_so3} is necessary and sufficient for
$\bar{R}$ to be the unique minimizer
within the geodesic ball, 
i.e., the Karcher mean, and
\cite{Afsari:2011} showed that it coincides with the global
minimizer, i.e., the Fréchet mean \citep{Le:2001}.

\begin{figure}
    \centering
    \includegraphics[width=0.7\linewidth]{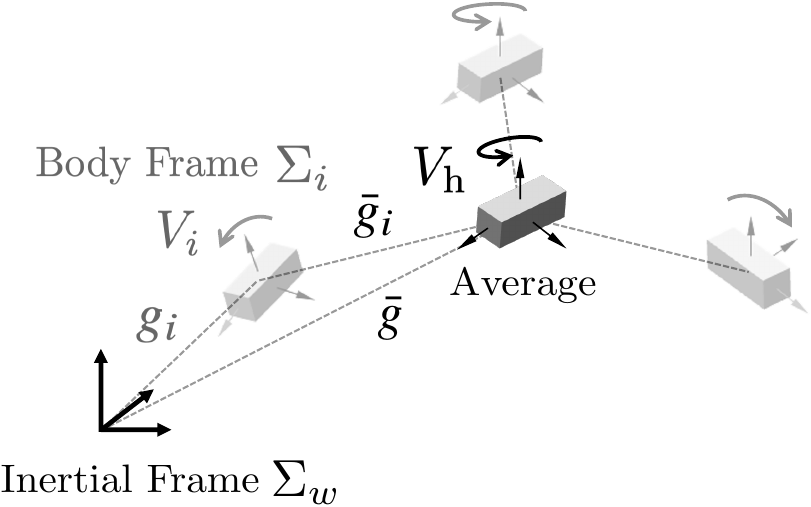}
    \caption{Average and rigid bodies in 3D space.}
    \label{fig:rigid_body_general}
\end{figure}

\subsection{Scenario and system architecture}
We consider a team of a human operator and $n$ rigid bodies in Euclidean space, 
indexed by $i\in\mathcal{N}:=\{1,2,\dots,n\}$, 
as shown in Fig.~\ref{fig:rigid_body_general}.
Let $\Sigma_w$ be the inertial frame and $\Sigma_i$ the body frame attached to the $i$-th rigid body.
The position of the $i$-th rigid body in $\Sigma_w$ is denoted by $p_i=[x_i\ y_i\ z_i]^\top\in\mathbb{R}^3$, and its attitude is denoted by $R_i\in SO(3)$.
The pose of rigid body $i$ relative
to $\Sigma_w$ is represented by the homogeneous
representation as follows:
\begin{align*}
    g_i=\begin{bmatrix}
    R_i & p_i\\[1pt]
    0_3^\top & 1
    \end{bmatrix}\in SE(3).
\end{align*}

Let $V_i = [v_i^\top\ \omega_i^\top]^\top \in \mathbb{R}^6$ denote the body
velocity of $\Sigma_i$, where $v_i \in \mathbb{R}^3$ and
$\omega_i \in \mathbb{R}^3$ are the linear and angular velocities expressed in $\Sigma_i$.
Then, the rigid-body motion is formulated as
\begin{align}
    \dot{g}_i = g_i \hat{V}_i,\quad 
    \hat{V}_i = \begin{bmatrix}
    \hat\omega_i & v_i\\
    0_3^\top & 0
    \end{bmatrix}\in\mathfrak{se}(3).
    \label{eqn:each_dynamics}
\end{align}

\begin{figure}
    \begin{center}
        \includegraphics[width=0.9\columnwidth]{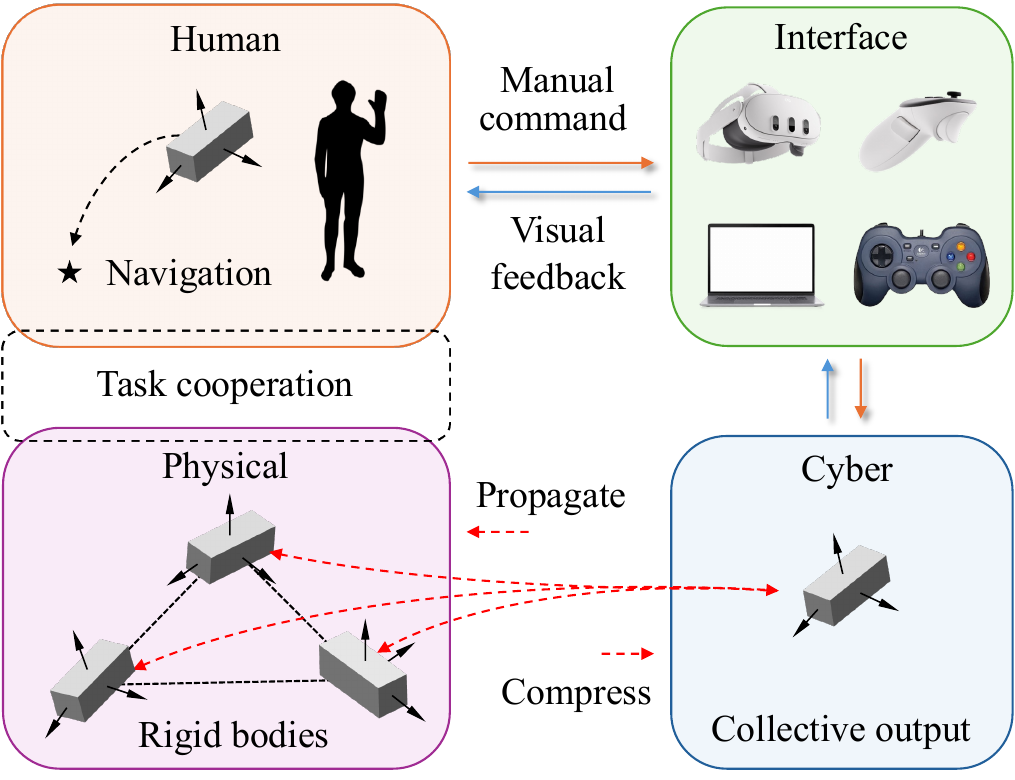}
        \caption{Illustration for the intended scenario.
        Through the interface, the human perceives and commands the virtual average, 
        whose motion is propagated to the physical rigid bodies, 
        while the information of the rigid bodies is compressed into the average. 
        This framework enables the human and the rigid bodies to accomplish the task cooperatively.}
        \label{fig:scenario}
    \end{center}
\end{figure}

In this paper, we suppose that a human operator and the rigid bodies
cooperatively determine the velocity input $V_i$.
The operator provides a manual command to navigate the rigid bodies,
while the autonomous controller executes tasks that require
coordinating the individual rigid bodies, such as coverage and
collision avoidance,
as illustrated in Figure~\ref{fig:scenario}.
The human operator visually perceives a collective output $y_\mathrm{h}$ of the rigid
bodies (e.g., their average position, average attitude, or average pose)
and sends a velocity command
$V_\mathrm{h} = [v_\mathrm{h}^\top\ \omega_\mathrm{h}^\top]^\top
\in \mathbb{R}^6$ to navigate the rigid bodies.
Meanwhile, the autonomous controller of each rigid body computes an
autonomous input
$V_{\mathrm{a}i} = [v_{\mathrm{a}i}^\top\ \omega_{\mathrm{a}i}^\top]^\top
\in \mathbb{R}^6$ to execute tasks that require coordinating the
individual rigid bodies.
The velocity input of rigid body $i$ is then given by
\begin{align*}
    V_i = V_{\mathrm{h}i} + V_{\mathrm{a}i},
\end{align*}
where $V_{\mathrm{h}i} = [v_{\mathrm{h}i}^\top\ \omega_{\mathrm{h}i}^\top]^\top \in \mathbb{R}^6$ 
denotes the input reflecting the manual command $V_\mathrm{h}$, 
whose design is given later.

Simply combining the autonomous input $V_{\mathrm{a}i}$ with
the manual command $V_{\mathrm{h}i}$ can cause
conflicts: the motions induced by $V_{\mathrm{a}i}$ also affect the
output $y_\mathrm{h}$ perceived by the operator, potentially disturbing the
manual operation and degrading both system stability and human
operability.
To avoid such conflicts, we employ stealthy control as in \cite{Terunuma:2025}.
For its definition, we first describe the collective dynamics of the
rigid bodies.
Collecting the individual poses and velocity inputs as
\begin{align*}
    g &:= (g_1, \ldots, g_n) \in SE(3)^n,\\
    U_\mathrm{h} &:= (\hat{V}_{\mathrm{h}1}, \ldots,\hat{V}_{\mathrm{h}n}) \in \mathfrak{se}(3)^n,\\
    {U}_\mathrm{a} &:= (\hat{V}_{\mathrm{a}1}, \ldots, \hat{V}_{\mathrm{a}n}) \in \mathfrak{se}(3)^n,\\
\end{align*}
where $SE(3)^n$ and $\mathfrak{se}(3)^n$ denote the $n$-fold direct
products of $SE(3)$ and its Lie algebra $\mathfrak{se}(3)$, respectively.
Then, the collective dynamics is rewritten as
\begin{align}
    \dot{g} = g\, (U_\mathrm{h}+U_\mathrm{a}),
    \label{eq:collective_kinematics}
\end{align}
where the sum and product are taken component-wise.
Here, we recall the definition of stealthy control.

\begin{definition}\citep{Terunuma:2025}
    Consider a dynamical system 
    of the form (\ref{eq:collective_kinematics}),
    with the output $y_\mathrm{h}$, the control input $U_{\mathrm{a}}$, and the external
    input $U_{\mathrm{h}}$. Then, the input signal $U_{\mathrm{a}}(\cdot)$ is said to be a
    stealthy control if
    $y_\mathrm{h}(t; U_{\mathrm{a}}(\cdot), U_{\mathrm{h}}(\cdot), g_{0}) = y_\mathrm{h}(t; 0, U_{\mathrm{h}}(\cdot), g_{0})$
    holds for all time $t$, any initial states $g_{0}$, and external input signal
    $U_{\mathrm{h}}(\cdot)$, where $y_\mathrm{h}(t; U_{\mathrm{a}}(\cdot), U_{\mathrm{h}}(\cdot), g_{0})$ denotes
    the output at time $t$ from the initial state $g_{0}\in SE(3)^n$ when the input signals
    $U_{\mathrm{a}}(\cdot), U_{\mathrm{h}}(\cdot)$ are applied to the system.
    \label{def:stealth_control}
\end{definition}
According to Definition \ref{def:stealth_control}, under a stealthy control, the output $y_\mathrm{h}$ depends only on the manual command $U_\mathrm{h}$.
In other words, the motion induced by the autonomous control $U_\mathrm{a}$ is imperceptible to the human operator.

In this paper, the specific form of the output $y_\mathrm{h}$ is given 
as the average pose of the rigid bodies:
\begin{align}
    \bar{g}=\begin{bmatrix}
    \bar{R} & \bar{p}\\
    0_3^\top & 1
    \end{bmatrix}\in SE(3),\quad
    \bar{p}=\dfrac{1}{n}\sum_{i\in\mathcal{N}}p_i,
    \label{eqn:average_pose}
\end{align}
with the Karcher mean $\bar{R}$ given by (\ref{eq:bar_R}).
Under the stealthy control, the individual inputs are designed such that the
average pose $\bar{g}$ evolves according to
\begin{align}
    \dot{\bar g} = \bar{g} \hat{V}_\mathrm{h}.
    \label{eq:dyn_avg_motion}
\end{align}
That is, the autonomous input $V_{\mathrm{a}i}$ is designed so as not to
affect $\bar{g}$, and the operator perceives only the motion commanded
by $V_{\mathrm{h}}$.

The control goal addressed in this paper is to design a semi-autonomous system 
that, under stealthy control, drives $\bar g$ toward a reference pose 
\begin{align*}
    g_r=\begin{bmatrix}
    R_r & p_r\\[1pt]
    0_3^\top & 1
    \end{bmatrix}\in SE(3),
\end{align*}
which is desirable for the operator, namely
\begin{subequations}
\begin{align}
    \label{eq:control_objective_trans}
    \lim_{t \to \infty} \| \bar p - p_r\| &= 0,\\
    \label{eq:control_objective_rot}
    \lim_{t \to \infty} \| \log(\bar R^\top R_r)^\vee\| &= 0.
\end{align}
\label{eq:control_objective}
\end{subequations}

\section{Stealthy control on $SE(3)$}
\label{sec:method}
In this section, we design stealthy control on $SE(3)$.
We first consider the translational motion,
and then extend the design to the rotational motion on $SO(3)$, deriving the condition for stealthy control.
Finally, we unify the two to formulate stealthy control on $SE(3)$.

\subsection{Condition for translational motion}
To achieve stealthy control, we design the autonomous control input $V_{\mathrm{a}i}$
such that 
it does not affect the average pose $\bar{g}$ in (\ref{eqn:average_pose}).
Let us first consider translational motion.
The time derivative of the average position is given by
\begin{align*}
  \dot{\bar{p}}
  = \dfrac{1}{n}\sum_{i\in\mathcal{N}}\dot{p}_{i}
  = \frac{1}{n}\sum_{i\in\mathcal{N}} R_i (v_{\mathrm{h}i}+v_{\mathrm{a}i}).
\end{align*}
Therefore, the output $\bar{p}$ is unaffected by the autonomous control inputs
$v_{\mathrm{a}i}$ when they satisfy
\begin{align}
    \sum_{i\in\mathcal{N}}  R_iv_{\mathrm{a}i} & = 0_3.
    \label{eqn:stealth_cond_trans}
\end{align}
The constraint (\ref{eqn:stealth_cond_trans}) can be rewritten as
\begin{align*}
    R^\top v_{\mathrm{a}} 
        &= 0_3,
\end{align*}
where
\begin{align*}
    R &= [R_1 \ R_2 \ \cdots \ R_n]^\top\in\mathbb{R}^{3n\times3},\\
    v_\mathrm{a}&=\begin{bmatrix}v_{\mathrm{a}1}^\top & v_{\mathrm{a}2}^\top & \cdots & v_{\mathrm{a}n}^\top\end{bmatrix}^\top\in\mathbb{R}^{3n}.
\end{align*}
To design the stealthy control, we multiply a
matrix $A^p(g)\in\mathbb{R}^{3n\times3n}$ to the arbitrarily designed translational velocity input $\tilde{v}_{\mathrm{a}}\in\mathbb{R}^{3n}$ as
\begin{align}
    v_{\mathrm{a}} & = A^p(g)\tilde{v}_\mathrm{a}.
    \label{eqn:v_a}
\end{align}
Then, the translational condition (\ref{eqn:stealth_cond_trans}) can be rewritten as
\begin{align}
    R^\top A^p(g)\tilde{v}_\mathrm{a}=0_{3}.
    \label{eqn:stealth_cond_trans_2}
\end{align}

\subsection{Condition for rotational motion}
Next, we extend stealthy control to the rotational motion on $SO(3)$.
Unlike the average position $\bar{p}$, the average attitude $\bar{R}$ is not
given explicitly but is implicitly characterized by the
condition~\eqref{eqn:karcher_mean_condition_so3}.
We therefore introduce an auxiliary attitude $Q \in SO(3)$ driven by
the manual command $\omega_\mathrm{h}$ as
\begin{align}
    \dot{Q} = Q\hat{\omega}_\mathrm{h},
    \label{eqn:Q_dynamics}
\end{align}
and derive the condition for stealthy control by requiring
that~\eqref{eqn:karcher_mean_condition_so3} be preserved over time.
To this end, we first present the following lemma.

\begin{lemma}
\label{lem:stealthy_rotation}
Consider the system in (\ref{eqn:each_dynamics}) and (\ref{eqn:Q_dynamics}).
If the inputs of the rigid bodies satisfy
\begin{align}
    \omega_{\mathrm{h}i} = R_i^\top Q\,\omega_\mathrm{h}
    &\qquad \forall i \in \mathcal{N},
    \label{eqn:omega_hi} \\
    \sum_{i\in\mathcal{N}} J_r^{-1}(\xi_{qi})\,\omega_{\mathrm{a}i} &= 0_3,
    \label{eqn:stealthy_control_condition_simplified}
\end{align}
where $\hat\xi_{qi}:=\log(Q^\top R_i)\in \mathfrak{so}(3)$ and
$J_r(\xi_{qi})\in\mathbb{R}^{3\times3}$ is the right Jacobian \citep{Murray:1994},
expressed as
\begin{align*}
    &J_r(\xi_{qi}) = I_3\!-\!\dfrac{1-\cos\|\xi_{qi}\|}{\|\xi_{qi}\|^2}\hat\xi_{qi}\!+\! \dfrac{\|\xi_{qi}\|-\sin\|\xi_{qi}\|}{\|\xi_{qi}\|^3}\hat\xi_{qi}^2,
\end{align*}
then $\sum_{i\in\mathcal{N}}\dot\xi_{qi}=0_3$ holds.
\end{lemma}
{\it Proof.}
We consider the relative dynamics between the auxiliary attitude $Q$ and 
each attitude $R_i$ as 
\begin{align}
    \dfrac{d}{dt}(Q^\top R_i) & = Q^\top R_i \hat\omega_i - \hat{\omega}_\mathrm{h}Q^\top R_i\notag\\
    &= Q^\top R_i(\omega_i-R_i^\top Q\omega_\mathrm{h})^\wedge.
    \label{eqn:relative_dynamics}
\end{align}
Using the right Jacobian $J_r(\xi_{qi})$, we express the angular velocity 
$\omega_i-R_i^\top Q{\omega_\mathrm{h}}$ in (\ref{eqn:relative_dynamics}) as
\begin{align*}
    &\omega_i-R_i^\top Q\omega_\mathrm{h} = J_r(\xi_{qi})\dot\xi_{qi}.
\end{align*}
Then, the time derivative of $\xi_{qi}$ is given by
\begin{align}
    \label{eqn:xi_dot}
    \dot\xi_{qi}&=J_r^{-1}(\xi_{qi})(\omega_i-R_i^\top Q\omega_\mathrm{h}).
\end{align}
Substituting~\eqref{eqn:omega_hi} and
\eqref{eqn:stealthy_control_condition_simplified} into
the sum of \eqref{eqn:xi_dot}, we have
\begin{align}
    \sum_{i\in\mathcal{N}} \dot\xi_{qi} & = \sum_{i\in\mathcal{N}} J_r^{-1}(\xi_{qi})(\omega_i-R_i^\top Q\omega_\mathrm{h})\notag\\
    & = \sum_{i\in\mathcal{N}} J_r^{-1}(\xi_{qi})(\omega_{\mathrm{h}i}+\omega_{\mathrm{a}i}-R_i^\top Q\omega_\mathrm{h})\notag\\
    & = \sum_{i\in\mathcal{N}} J_r^{-1}(\xi_{qi})\omega_{\mathrm{a}i}=0_3.
    \label{eqn:karcher_necessary_deriv}
\end{align}
This completes the proof.
\hfill $\square$

Let us select the initial value of $Q$ as $Q(0) = \bar R(0)$. 
Then, $\sum \xi_{qi}(0) = 0$ holds. 
We see from \eqref{eqn:karcher_necessary_deriv} that $\sum \xi_{qi}(t) = 0$ holds for all time, 
meaning that $Q$ remains the Karcher mean of the rotation matrices. 
Accordingly, we can identify $Q$ as the rotational average $\bar R$ under \eqref{eqn:Q_dynamics} and \eqref{eqn:omega_hi}.

The inverse of the right Jacobian in~\eqref{eqn:xi_dot}
is given by
\begin{align*}
    J_r^{-1}(\xi_{qi})\!=\!I_3\!+\!\frac{1}{2}\hat{\xi}_{qi}
    \!+\!\left(\!\frac{1}{\|\xi_{qi}\|^2}
    \!-\!\frac{1\!+\!\cos\|\xi_{qi}\|}
    {2\|\xi_{qi}\|\sin\|\xi_{qi}\|}\!\right)
    \!\hat{\xi}_{qi}^2.
\end{align*}
Although the third term takes the indeterminate form $0/0$ as
$\|\xi_{qi}\| \to 0$, its direct evaluation suffers from
numerical cancellation.
Therefore, when $\|\xi_{qi}\|$ is small, we use the Taylor
approximation
\begin{align*}
    J_r^{-1}(\xi_{qi}) \approx I_3
    + \frac{1}{2}\hat{\xi}_{qi}
    + \frac{1}{12}\hat{\xi}_{qi}^2.
\end{align*}
The constraint (\ref{eqn:stealthy_control_condition_simplified}) can be rewritten as
\begin{align}
    J^\top(\xi) \omega_{\mathrm{a}} 
        &= 0_{3},
    \label{stealthy_control_condition_simplified_2}
\end{align}
where
\begin{align*}
    J(\xi)&=[J_r^{-1}(\xi_{q1})\ J_r^{-1}(\xi_{q2})\ \cdots\ J_r^{-1}(\xi_{qn})]^\top\in\mathbb{R}^{3n\times3},\\
    \omega_{\mathrm{a}} & = \begin{bmatrix}\omega_{\mathrm{a}1}^{\top}&\omega_{\mathrm{a}2}^{\top}&\cdots&\omega_{\mathrm{a}n}^{\top}\end{bmatrix}^{\top}\in\mathbb{R}^{3n},
\end{align*}
and $\xi=[\xi_{q1}^\top\,\xi_{q2}^\top\,\ldots\,\xi_{qn}^\top]^\top\in\mathbb{R}^{3n}$ is the collective rotation vector of all rigid bodies.
To design stealthy control, we multiply a
matrix $A^\xi(g)\in\mathbb{R}^{3n\times3n}$ to an arbitrarily designed angular velocity input $\tilde{\omega}_{\mathrm{a}}\in\mathbb{R}^{3n}$ as
\begin{align}
    \omega_{\mathrm{a}} & = A^\xi(g)\tilde\omega_{\mathrm{a}}.
    \label{eqn:omega_a}
\end{align}
Then, the rotational condition (\ref{eqn:stealthy_control_condition_simplified}) can be rewritten
as
\begin{align}
    J^\top(\xi)A^\xi(g)\tilde\omega_{\mathrm{a}}=0_{3}.
    \label{eqn:stealthy_control_condition_simplified_2}
\end{align}

\subsection{Unified representation}
Finally, we unify the translational and rotational results to represent stealthy control on $SE(3)$.
Let us denote the relative pose as $\bar{g}_i=\bar{g}^{-1}g_i \in SE(3)$.
The time derivative of $\bar{g}_i$ is given by
\begin{align}
    \dot{\bar{g}}_i & = \bar{g}_i \hat{V}_i - \hat{V}_\mathrm{h}\bar{g}_i\notag\\
    & = \bar{g}_i\left(V_i-\mathrm{Ad}_{\bar{g}_i^{-1}}V_\mathrm{h}\right)^\wedge\notag\\
    & = \bar{g}_i\left(V_{\mathrm{h}i}+V_{\mathrm{a}i}-\mathrm{Ad}_{\bar{g}_i^{-1}}V_\mathrm{h}\right)^\wedge,
    \label{eqn:time_derivative_bar_gi}
\end{align}
where $\mathrm{Ad}_{\bar{g}_i^{-1}}\in\mathbb{R}^{6\times6}$ is the adjoint representation of $SE(3)$, given by
\begin{align*}
    \mathrm{Ad}_{\bar{g}_i^{-1}} :=
    \begin{bmatrix}
    R_i^\top \bar{R} & R_i^\top(\bar{p}-p_i)^\wedge\bar{R} \\
    O_{3} & R_i^\top \bar{R} 
    \end{bmatrix}.
\end{align*}
Then, we design the signal reflecting the manual command $V_\mathrm{h}$ for rigid body $i$ as
\begin{align}
    V_{\mathrm{h}i} & = \mathrm{Ad}_{\bar{g}_i^{-1}}V_\mathrm{h}.
    \label{eqn:command_distribution}
\end{align}
Consequently, the dynamics (\ref{eqn:time_derivative_bar_gi}) can be simplified as
\begin{align*}
    \dot{\bar{g}}_i & = \bar{g}_i\hat{V}_{\mathrm{a}i},
\end{align*}
which means the manual command $V_\mathrm{h}$ does not contribute to the relative motion, 
but acts solely on the average motion.

\begin{figure}
    \begin{center}
        \includegraphics[width=0.95\columnwidth]{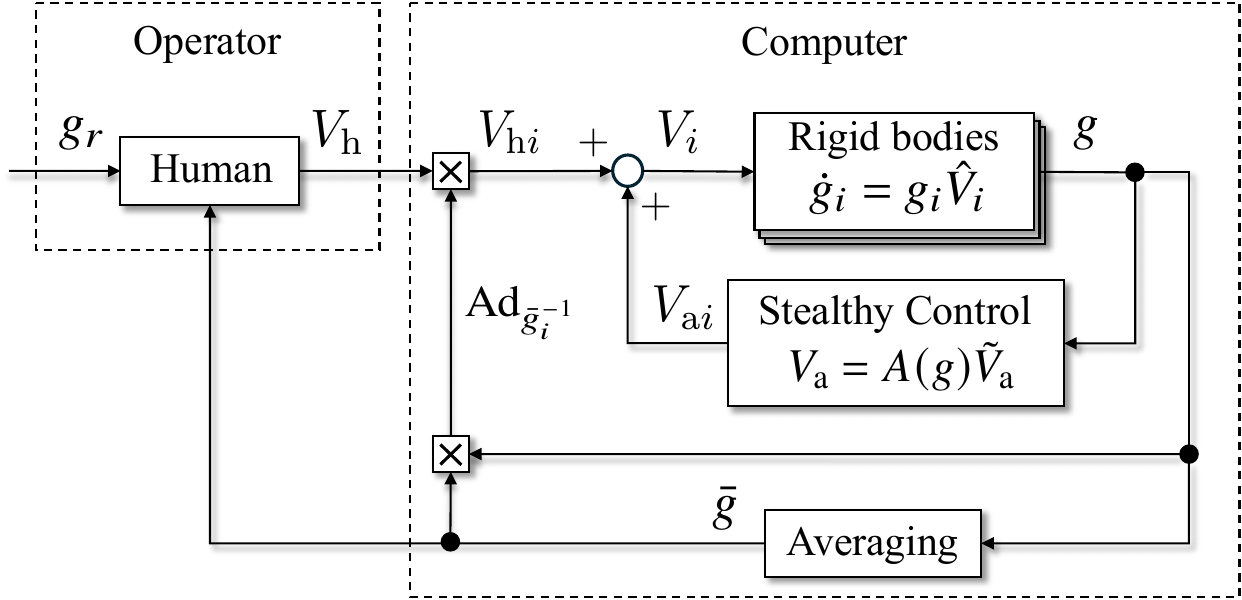}
        \caption{System architecture of stealthy control on $SE(3)$.}
        \label{fig:stealth_architecture}
    \end{center}
\end{figure}

Next, we define the concatenated vectors of autonomous control input $V_\mathrm{a}$ and
arbitrarily designed input $\tilde{V}_\mathrm{a}$ as:
\begin{align*}
    V_\mathrm{a}&=\begin{bmatrix}V_{\mathrm{a}1}^\top & V_{\mathrm{a}2}^\top & \cdots & V_{\mathrm{a}n}^\top\end{bmatrix}^\top\in\mathbb{R}^{6n},\\
    \tilde{V}_\mathrm{a}&=\begin{bmatrix}\tilde{V}_{\mathrm{a}1}^\top & \tilde{V}_{\mathrm{a}2}^\top & \cdots & \tilde{V}_{\mathrm{a}n}^\top\end{bmatrix}^\top\in\mathbb{R}^{6n}.
\end{align*}
By combining (\ref{eqn:v_a}) and (\ref{eqn:omega_a}), stealthy control on $SE(3)$ can be formulated as follows:
\begin{align}
    \label{eq:stealth_control_input}    
    V_\mathrm{a}=&
    A(g)\tilde{V}_\mathrm{a},\\
        A(g) :=&
\begin{bmatrix}
    \alpha_{11} & O_3          & \cdots & \alpha_{1n} & O_3          \\
    O_3           & \beta_{11} & \cdots & O_3           & \beta_{1n} \\
    \vdots      & \vdots     & \ddots & \vdots      & \vdots     \\
    \alpha_{n1} & O_3          & \cdots & \alpha_{nn} & O_3          \\
    O_3           & \beta_{n1} & \cdots & O_3           & \beta_{nn}
\end{bmatrix}\in\mathbb{R}^{6n\times6n},\notag
\end{align}
where
\begin{align*}
\alpha_{ij} &:= [A^p(g)]_{(i,j)} \in \mathbb{R}^{3\times 3}\quad && \forall i,j\in\mathcal{N},\\
\beta_{ij} &:= [A^\xi(g)]_{(i,j)} \in \mathbb{R}^{3\times 3}&& \forall i,j\in\mathcal{N}.
\end{align*} 
The overall system architecture is illustrated in Figure~\ref{fig:stealth_architecture}.
\begin{theorem}
    Consider the system in (\ref{eqn:each_dynamics}).
    Denote $i$-th column of $R$ and $J(\xi)$ 
    by $e_i^p(g)\in \mathbb{R}^{3n}$ and $e_i^\xi({g})\in \mathbb{R}^{3n}$, respectively.
    Suppose that the matrix $A(g)$ in (\ref{eq:stealth_control_input}) 
    is designed so that
    \begin{align*}
        \normalfont e_i^{p}(g)\in\text{ker}\left((A^{p}(g))^\top\right),   \quad 
        e_i^{\xi}(g)\in\text{ker}\left((A^\xi(g))^\top\right)&&\\
        \forall i =1,2,3.&&
    \end{align*}
    Then, the input (\ref{eq:stealth_control_input}) constitutes a
    stealthy control.
\end{theorem}
{\it Proof.}
    We first consider the translational motion.
    From (\ref{eqn:each_dynamics}), (\ref{eqn:average_pose}) and (\ref{eqn:command_distribution}), 
    the time derivative of $\bar{p}$ is given by
    \begin{align*}
        \dot{\bar{p}} & = \dfrac{1}{n}\sum_{i\in\mathcal{N}}\dot{p}_{i}
                        = \dfrac{1}{n}\sum_{i\in\mathcal{N}}R_i(v_{\mathrm{h}i}+v_{\mathrm{a}i})\\
                      & = \dfrac{1}{n}\sum_{i\in\mathcal{N}}R_i\left(R_i^\top\bar{R}\,v_\mathrm{h} + R_i^\top(\bar{p}-p_i)^\wedge\bar{R}\,\omega_{\mathrm{h}}+v_{\mathrm{a}i}\right)\\
                      & = \bar{R}v_{\mathrm{h}}+\dfrac{1}{n}\left\{\sum_{i\in\mathcal{N}}(\bar{p}-p_i)^\wedge\bar{R}\,\omega_{\mathrm{h}}+R^\top A^{p}(g)\tilde{v}_{\mathrm{a}}\right\}\\
                      & = \bar{R}v_{\mathrm{h}}.
    \end{align*}
    This is consistent with (\ref{eq:dyn_avg_motion}) and
    implies that the average position $\bar{p}$ depends only on the manual command $v_{\mathrm{h}}$.
    Hence, $v_{\mathrm{a}}$ is a stealthy control.
    
    Next, we consider the rotational part.
    Setting $e_i^{\xi}(g)\in\text{ker}\left((A^\xi(\xi))^\top\right)$ yields $J^\top(\xi)A^\xi(g)=O_{3n}$,
    which ensures that the condition (\ref{eqn:stealthy_control_condition_simplified_2}) is satisfied.
    By Lemma~\ref{lem:stealthy_rotation},
    $\dot{\bar{R}} = \bar{R}\hat{\omega}_\mathrm{h}$ holds, which implies
    that the Karcher mean $\bar{R}$ depends only on the manual command
    $\omega_\mathrm{h}$.
    Hence, $\omega_\mathrm{a}$ is a stealthy control.
    
    Therefore, $V_{\mathrm{a}}$ does not contribute to the evolution of the average pose
    $\bar{g}$, and $V_{\mathrm{a}}$ is a stealthy control.
\hfill $\square$

Because of the redundancy inherent in the rigid bodies, 
the matrices satisfying (\ref{eqn:stealth_cond_trans_2}) and (\ref{eqn:stealthy_control_condition_simplified_2}) are not uniquely determined.
Here, we choose them as following:
\begin{subequations}
\begin{align}
    A^p(g) & = I_{3n} - R\left(R^\top R\right)^{-1}R^\top,\\
    A^\xi(g) & = I_{3n}-J(\xi)(J^\top(\xi) J(\xi))^{-1}J^\top(\xi).
\end{align}
\label{eqn:matrix_design}
\end{subequations}
\begin{remark}
Note that computing the Karcher mean $\bar{R}$ numerically is not only expensive 
but also requires the rotations to be sufficiently close to one another for the mean to be unique as in (\ref{eqn:karcher_condition}).
In ideal settings such as simulations, 
if $Q$ and $\bar{R}$ coincide initially,  
updating $Q$ according to~\eqref{eqn:Q_dynamics} 
is equivalent to recomputing the Karcher mean $\bar{R}$ at
every control loop.
We therefore compute the Karcher mean only once to initialize $Q=\bar{R}$ and update $Q$ via (\ref{eqn:Q_dynamics}).
In practice, however, this open-loop propagation is subject to
integration errors, tracking errors, and disturbances, which may cause
$Q$ to drift from the actual Karcher mean $\bar{R}$.
Such drift can be compensated by periodically correcting $Q$
toward the Karcher mean $\bar{R}$.
\end{remark}
\begin{remark}
The scheme in~\eqref{eqn:command_distribution} allocates the manual command uniformly across the rigid bodies, 
consistent with the unweighted definition of the average pose.
This choice is not essential; 
both the command allocation and the average pose can instead be weighted by task-relevant criteria, 
such as coverage progress, remaining actuation capacity, or proximity to obstacles. Assigning more of the commanded motion to less constrained rigid bodies 
may then improve task performance without compromising stealthy control.
\end{remark}

\begin{figure*}
    \begin{center}
        \subfloat[without stealthy control ($V_\mathrm{a}=\tilde{V}_\mathrm{a}$)]
        {\includegraphics[width=0.49\textwidth]{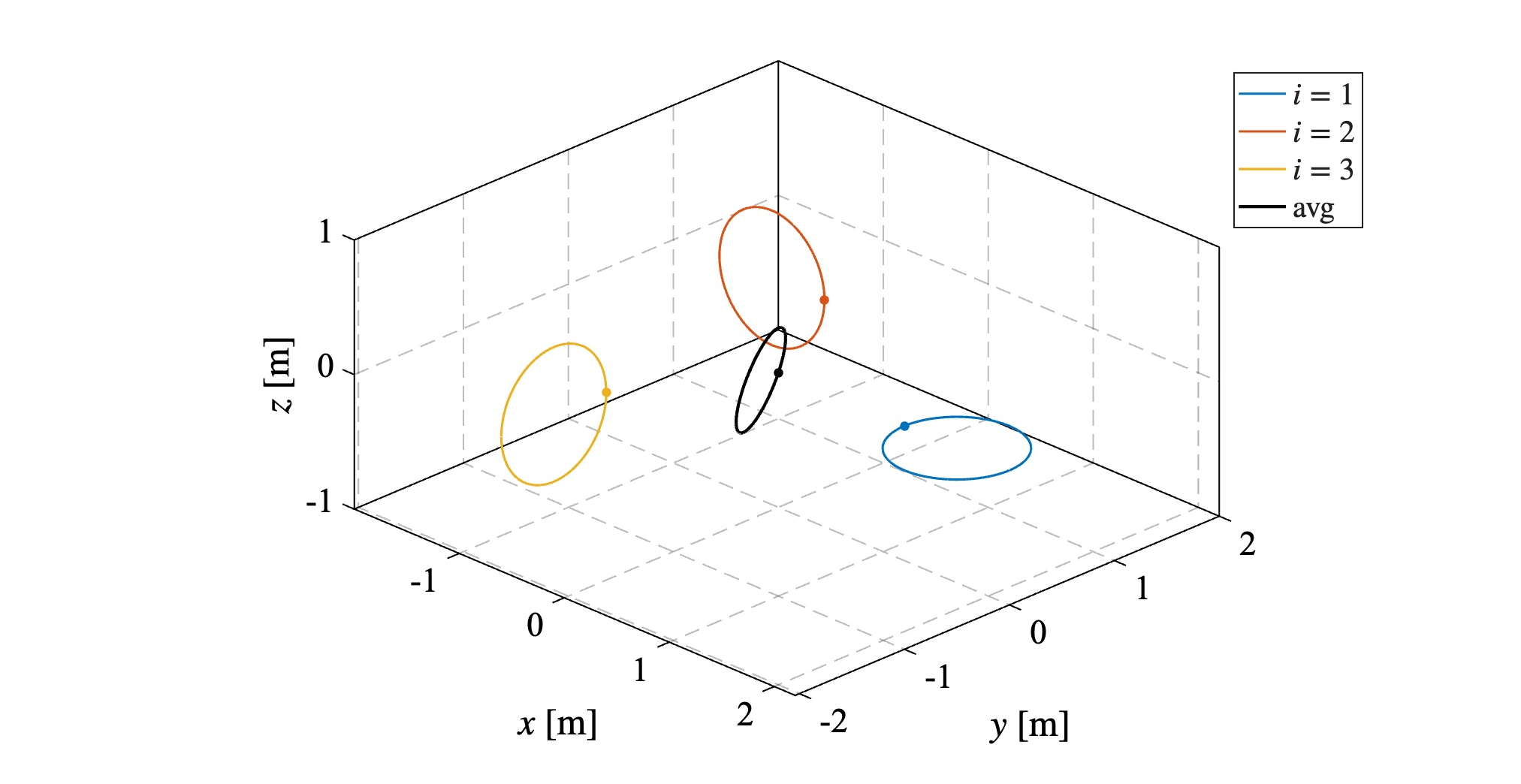}
        \label{fig:position_3d_without}}
        \hfill
        \subfloat[with stealthy control ($V_\mathrm{a}=A(g)\tilde{V}_\mathrm{a}$)]
        {\includegraphics[width=0.49\textwidth]{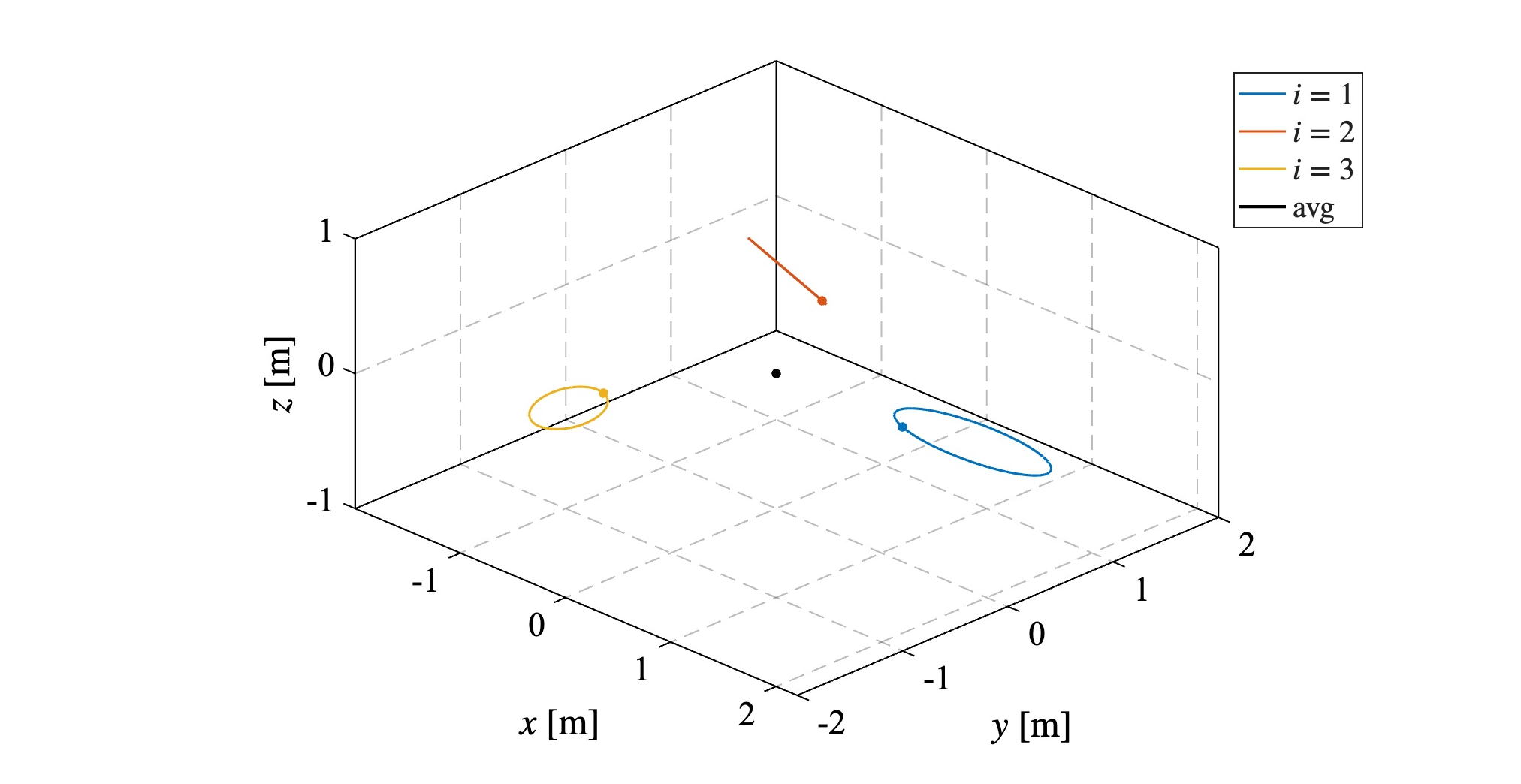}
        \label{fig:position_3d_with}}
        \caption{Paths for circular motion (a) without (b) with stealthy control.
        The dots indicate the initial position.}
        \label{fig:position_3d}
    \end{center}
\end{figure*}

\subsection{Basic verification without human navigation}
This subsection verifies that the proposed stealthy control keeps the average pose unchanged regardless of the arbitrary input $\tilde{V}_\mathrm{a}$.
Since this property should hold without any human input,
we set the manual command to zero ($V_\mathrm{h} = 0_6$).
We consider $n = 3$ rigid bodies, and
the arbitrary input $\tilde{V}_\mathrm{a}$ is designed as
\begin{align*}
    \tilde{v}_{\mathrm{a}1} & = R_1^\top(t)\cdot r^\mathrm{trj}\begin{bmatrix}
        \Omega\sin\left(\Omega t\right)&
        \Omega\cos\left(\Omega t\right)&
        0
    \end{bmatrix}^\top,\\
    \tilde{v}_{\mathrm{a}2}  &= R_2^\top(t)\cdot r^\mathrm{trj}\begin{bmatrix}
        -\Omega\sin\left(\Omega t\right)&
        0&
        \Omega\cos\left(\Omega t\right)
    \end{bmatrix}^\top,\\
    \tilde{v}_{\mathrm{a}3} &= R_3^\top(t)\cdot r^\mathrm{trj}\begin{bmatrix}
        0&
        -\Omega\sin\left(\Omega t\right)&
        \Omega\cos\left(\Omega t\right)
    \end{bmatrix}^\top,\\
    \tilde{\omega}_{\mathrm{a}1} & = 0.1\begin{bmatrix}
        \cos\left(\Omega t\right)&
        \sin\left(\Omega t\right)&
        0
    \end{bmatrix}^\top,\\
    \tilde{\omega}_{\mathrm{a}2}  &= 0.1\begin{bmatrix}
        \cos\left(\Omega t\right)&
        0&
        \sin\left(\Omega t\right)
    \end{bmatrix}^\top,\\
    \tilde{\omega}_{\mathrm{a}3} &= 0.1\begin{bmatrix}
        0&
        \cos\left(\Omega t\right)&
        \sin\left(\Omega t\right)
    \end{bmatrix}^\top,
\end{align*}
where $\Omega = 2\pi/T$, and $T$ denotes the simulation time.
The translational input $\tilde{v}_{\mathrm{a}i}$ makes each robot
trace a circular trajectory of radius $r^\mathrm{trj}$.

The simulation was conducted for $t \in [0, T]$ with $T = 20$~s.
The initial poses were set to $p_i = 1.5\,a_i$ and
$R_i = \exp(\pi\hat{a}_i/6)$, where
$a_i = [\cos(2\pi(i-1)/3)\ \ \sin(2\pi(i-1)/3)\ \ 0]^\top$.
These initial poses yield $\bar{p} = 0_3$ and $\bar{R} = I_3$.
The radius of the circular trajectory was set to $r^\mathrm{trj} = 0.5$~m.
For verification of the proposed method, 
the Karcher mean $\bar{R}$ was computed numerically as in~\cite{Manton:2004}, 
where the magnitude of $\tilde{V}_{\mathrm{a}}$ was
chosen such that~\eqref{eqn:karcher_condition} holds at all times.
\begin{figure}
    \begin{center}
        \subfloat[without stealthy control]
        {\includegraphics[width=0.5\columnwidth]{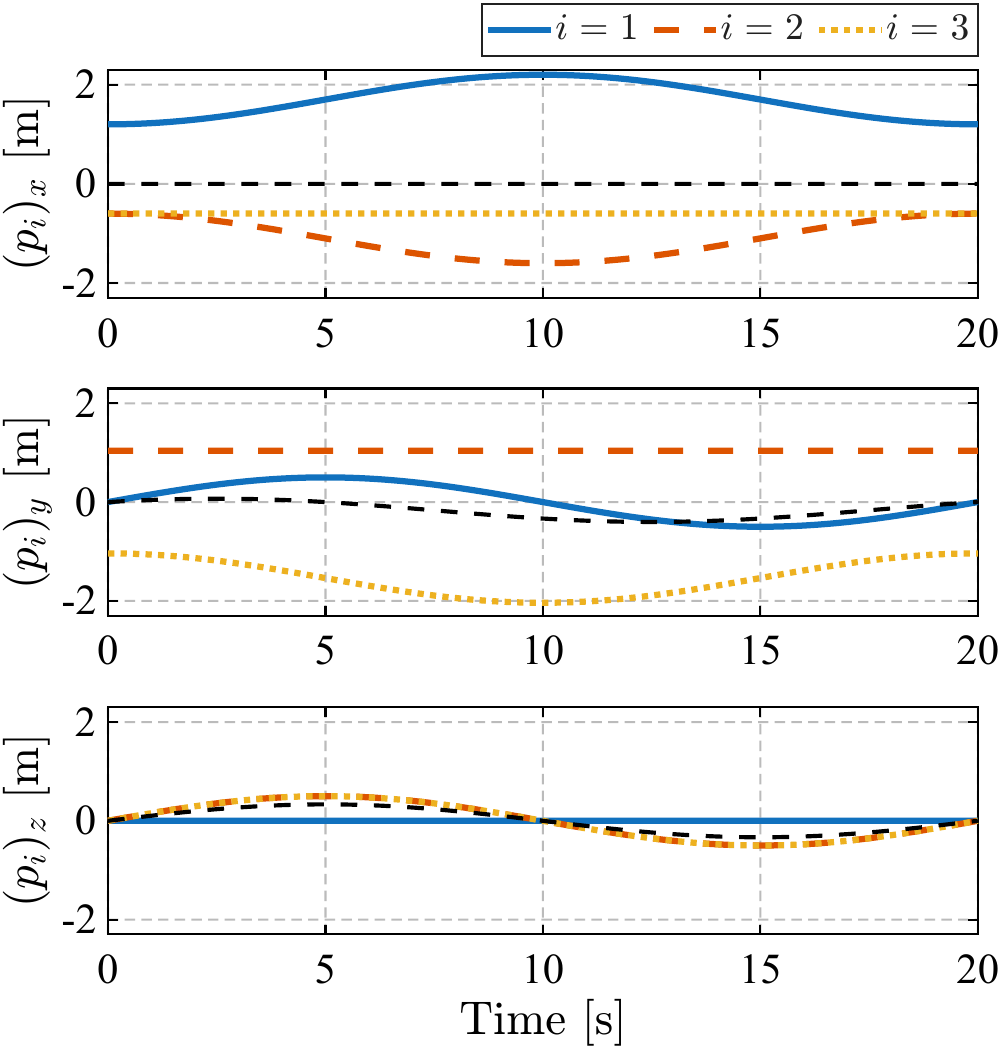}
        \label{fig:position_without}}
        \hfill
        \subfloat[with stealthy control]
        {\includegraphics[width=0.47\columnwidth]{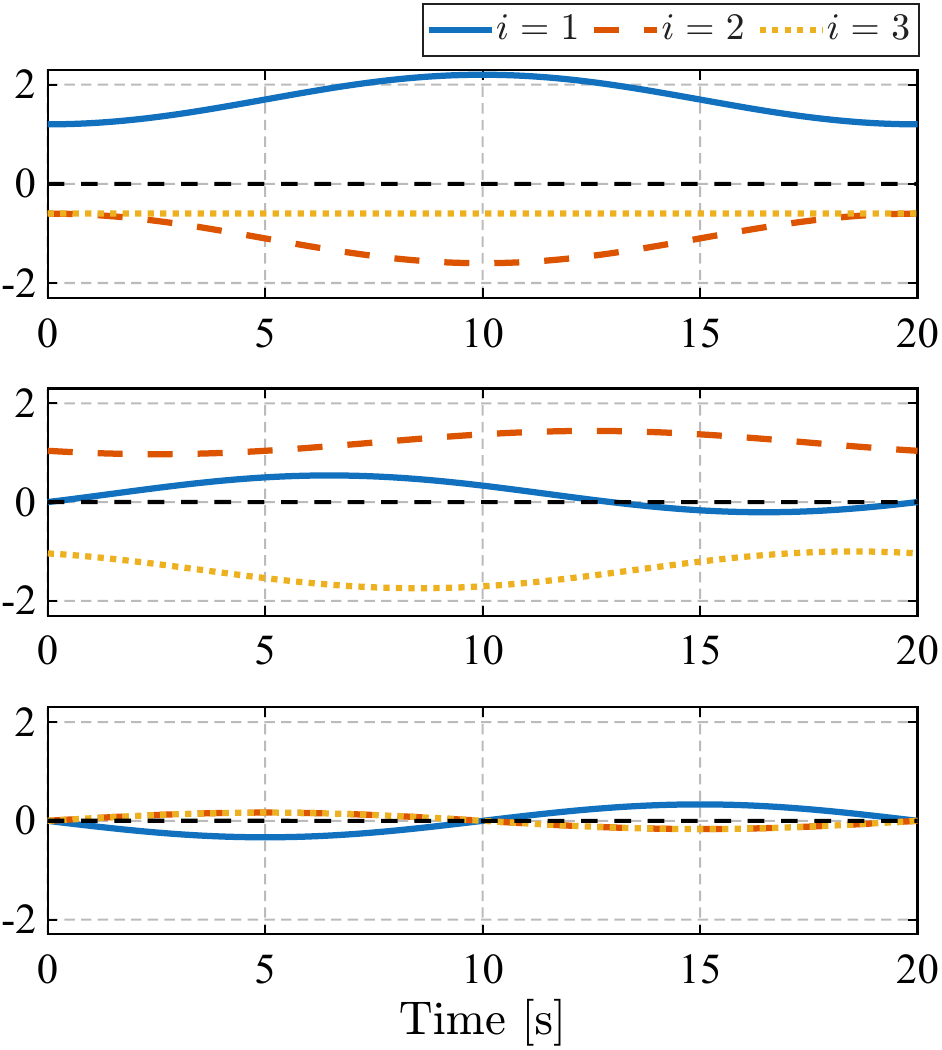}
        \label{fig:position_with}}
        \caption{Time responses of the average (black dashed) and each rigid-body position (a) without (b) with stealthy control.}
        \label{fig:position_time_response}
    \end{center}
\end{figure}
\begin{figure}
    \begin{center}
        \subfloat[without stealthy control]
        {\includegraphics[width=0.5\columnwidth]{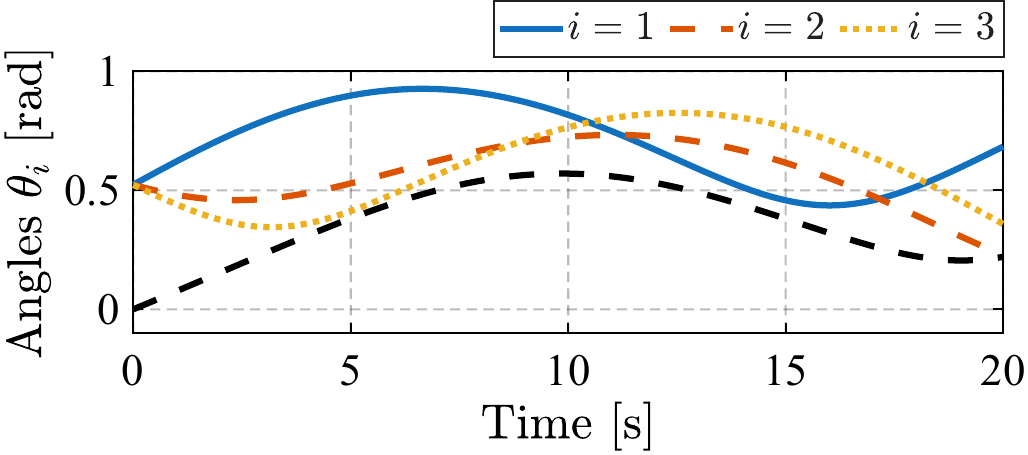}
        \label{fig:angle_without}}
        \hfill
        \subfloat[with stealthy control]
        {\includegraphics[width=0.47\columnwidth]{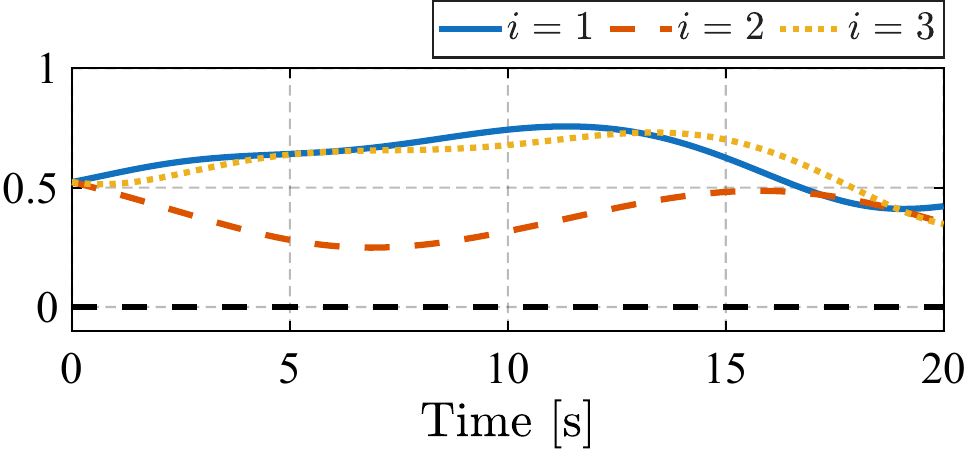}
        \label{fig:angle_with}}
        \caption{Time responses of the average (black dashed) and each rigid-body rotation angle (a) without (b) with stealthy control.}
        \label{fig:angle}
    \end{center}
\end{figure}

Figure~\ref{fig:position_3d} compares the paths obtained without and with the stealthy control. 
In Figure~\ref{fig:position_3d_without}, the average position drifts away from the origin, since the autonomous motion of each rigid body directly affects the average. 
In contrast, Figure~\ref{fig:position_3d_with} shows that the average position remains at the origin.
These results demonstrate that the stealthy control successfully decouples the average motion from the autonomous control.

Figure~\ref{fig:position_time_response} shows the time responses of the position,
where the average position $\bar{p}$ also remains at its initial value,
confirming that the stealthy control does not affect the average translational motion.
Figure~\ref{fig:angle} shows the time responses of the rotation angle.
The average angle remains equal to its initial value,
which demonstrates that the average attitude $\bar{R}$ is not affected by the stealthy control.

\begin{figure}
    \centering
    \subfloat[Translational control inputs $\tilde{v}_\mathrm{a}$ and $v_\mathrm{a}$]{
        \includegraphics[width=\columnwidth]{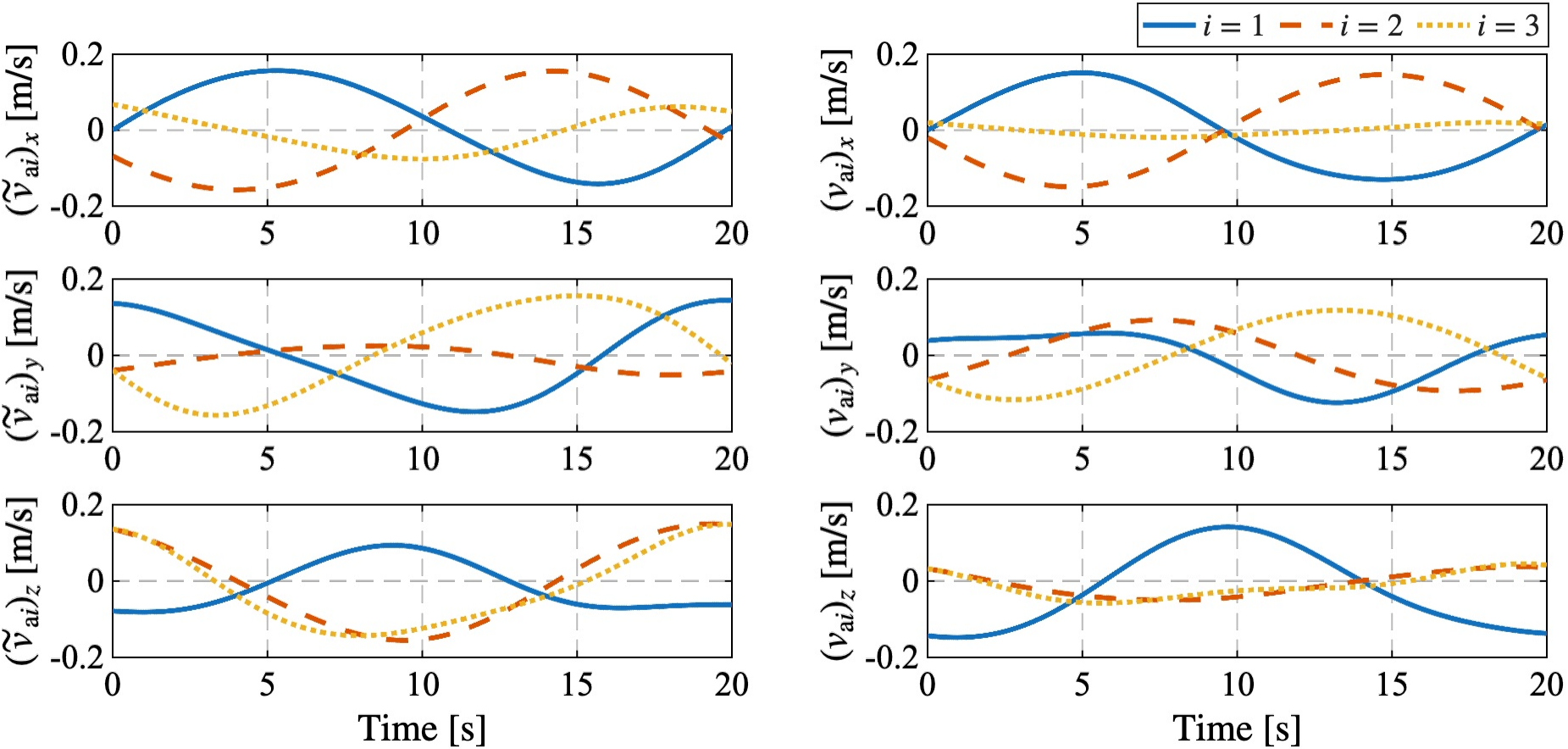}
        \label{fig:stealth_va}}
    \\[3pt]
    \subfloat[Rotational control inputs $\tilde{\omega}_\mathrm{a}$ and $\omega_\mathrm{a}$]{
        \includegraphics[width=\columnwidth]{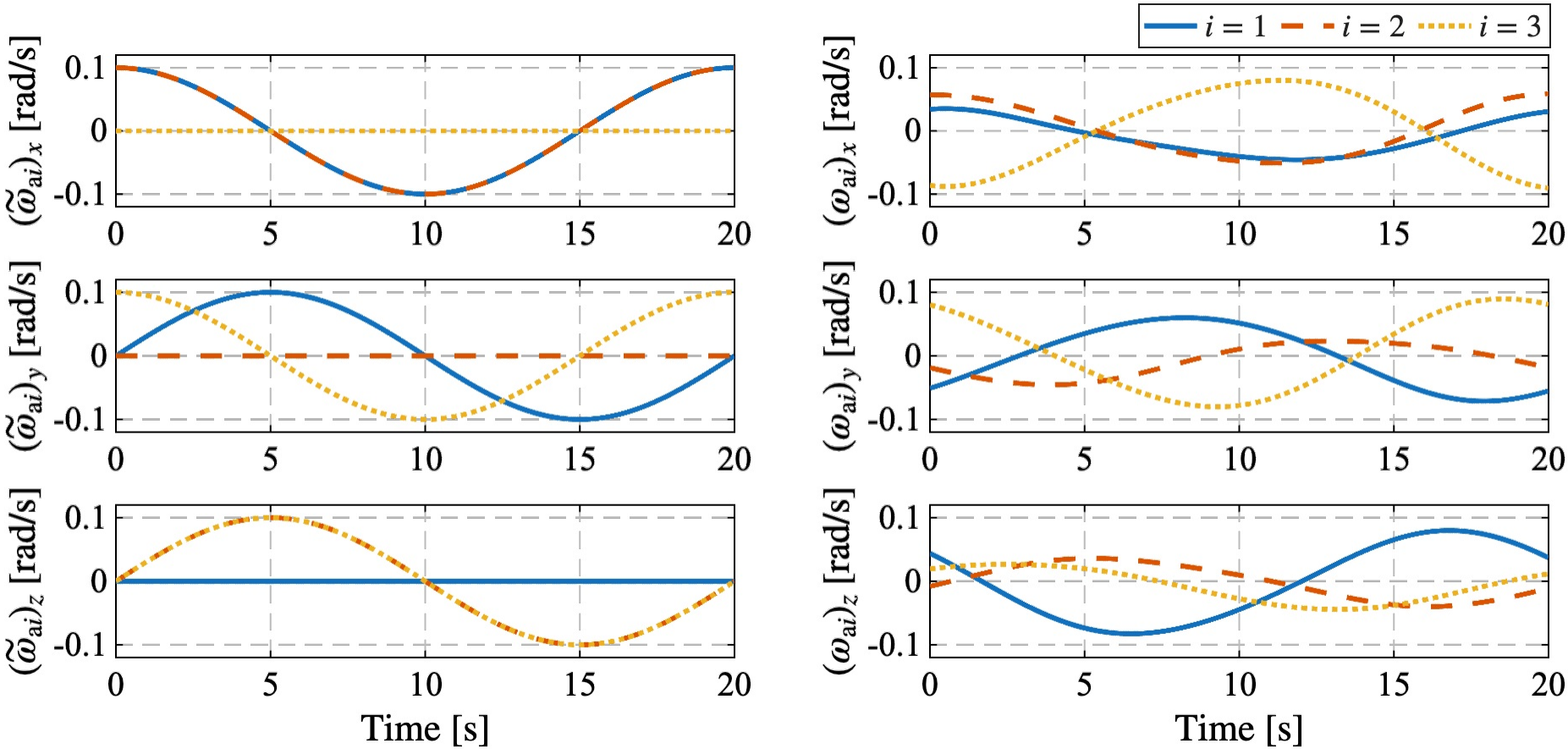}
        \label{fig:stealth_omegaa}}
    \caption{Time responses of the inputs $\tilde{V}_\mathrm{a}$ and $V_\mathrm{a}$.}
    \label{fig:stealth_inputs}
\end{figure}

Figure~\ref{fig:stealth_va} shows the translational control inputs, arbitrary (left) and stealthy (right). Similarly, Figure~\ref{fig:stealth_omegaa} shows the rotational control inputs in the same manner.
Since the matrices are designed utilizing the pseudo-inverse in (\ref{eqn:matrix_design}), 
the stealthy control input minimizes the deviation from the arbitrary control input in the least-squares sense.

\section{Application 1: Coverage control}
\label{sec:application1}
In this section, we demonstrate the applicability of the proposed framework to coverage control for efficient environmental monitoring.
We consider a group of drones, each equipped with a gimbal-mounted camera, whose collective behavior is guided by a human operator through the manipulation of their average camera pose.
To this end, we integrate the proposed stealthy control with the angle-aware coverage control strategy introduced by \cite{Monden:2026}.
We first describe the simulation setup, 
where the stealthy control and the coverage are formulated as constraints of an optimization problem, 
and then present the simulation results.
\subsection{Simulation setup}
\begin{figure}
    \begin{center}
        \includegraphics[width=0.75\columnwidth]
        {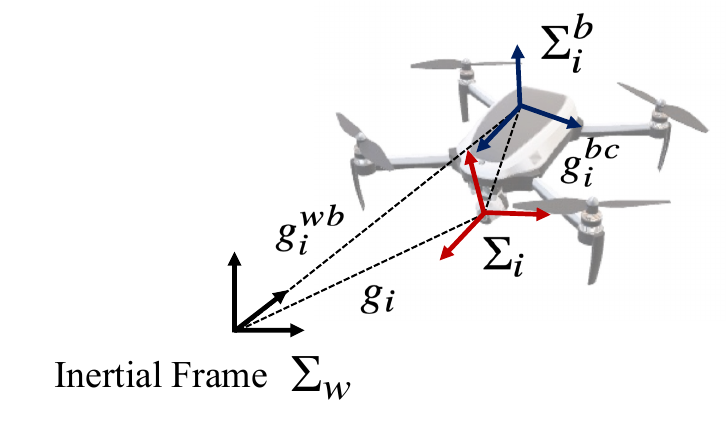}
        \caption{Arrangement of the body-fixed frame $\Sigma_i^b$
        and the camera frame $\Sigma_i$.}
        \label{fig:relative_camera_frame}
    \end{center}
\end{figure}

We consider $n=3$ drones, each equipped with a 2-DOF camera gimbal consisting of tilt and roll joints.
For drone $i$, the camera frame is assigned to $\Sigma_i$ defined
in Section~\ref{sec:problem_settings}, and the body frame is denoted by $\Sigma_i^b$,
as illustrated in Figure~\ref{fig:relative_camera_frame}.
The pose of $\Sigma_i^b$ relative to the world frame $\Sigma_w$
is denoted by
\begin{align*}
    g_i^{wb} =
    \begin{bmatrix}
        R_i^{wb} & p_i^{wb} \\[2pt]
        0_3^\top & 1
    \end{bmatrix}
    \in SE(3),
\end{align*}
where $p_i^{wb} \in \mathbb{R}^3$ and $R_i^{wb} \in SO(3)$ are
the position and the rotation matrix, respectively.
The motion of the drone body is then described by
\begin{align*}
    \dot{g}_i^{wb} = g_i^{wb} \hat{V}_i^b,
\end{align*}
where $V_i^b=[(v_i^b)^\top\ (\omega_i^b)^\top]^\top \in \mathbb{R}^6$ is the body velocity of $\Sigma_i^b$.
The pose of the camera frame relative to the body frame is given by $g_i^{bc} = (g_i^{wb})^{-1} g_i$,
and its body velocity $V_i^{bc} \in \mathbb{R}^6$ is defined by
$\dot{g}_i^{bc} = g_i^{bc} \hat{V}_i^{bc}$.
The camera velocity $V_i$ is then obtained from $V_i^b$ and $V_i^{bc}$ as
\begin{align}
    V_{i}
    &= \begin{bmatrix}
        \mathrm{Ad}_{(g_i^{bc})^{-1}} & I_{6}
    \end{bmatrix}
    \begin{bmatrix}
        V_{i}^b \\[2pt] V_{i}^{bc}
    \end{bmatrix}.
    \label{eqn:body_cam_vel}
\end{align}

We assume that the translational velocity $v_i^b \in \mathbb{R}^3$
and the yaw rate $(\omega_i^b)_z$ of the drone body, 
as well as the angular velocities of the tilt and roll joints of the gimbal, 
can be directly commanded.
Letting the tilt and roll angles be $\psi_i^\mathrm{t}$ and $\psi_i^\mathrm{r}$, the  velocities acting on the drones are given by
    \begin{align*}
        u_i=&
        \begin{bmatrix}
        (v_{i}^b)^\top\ (\omega^b_i)_z\ \dot{\psi}_{i}^\mathrm{t}\ \dot{\psi}_{i}^\mathrm{r}
        \end{bmatrix}^\top=
        u_{\mathrm{h}i}+u_{\mathrm{a}i}\in \mathbb{R}^6,\\
        u_{\mathrm{h}i} =&
        \begin{bmatrix}
        (v_{\mathrm{h}i}^b)^\top\ (\omega^b_{\mathrm{h}i})_z\ \dot{\psi}_{\mathrm{h}i}^\mathrm{t}\ \dot{\psi}_{\mathrm{h}i}^\mathrm{r}
        \end{bmatrix}^\top,\\
        u_{\mathrm{a}i} =&
        \begin{bmatrix}
        (v_{\mathrm{a}i}^b)^\top\ (\omega^b_{\mathrm{a}i})_z\ \dot{\psi}_{\mathrm{a}i}^\mathrm{t}\ \dot{\psi}_{\mathrm{a}i}^\mathrm{r}
        \end{bmatrix}^\top,
    \end{align*}
    where $u_{\mathrm{h}i}$, $u_{\mathrm{a}i}$ are the velocity inputs reflecting manual
    command and the autonomous control input, respectively.
    Then, the velocities acting on the drones are linked with $V_i^b$ and $V_i^{bc}$ through matrices as:
    \begin{align}
    \label{eqn:jacobian}
        \begin{bmatrix}
        V_{i}^b \\[2pt]  V_{i}^{bc}
        \end{bmatrix}
        =&\begin{bmatrix}
            \Phi_1 & O_{6\times 2}\\
            O_{6\times 4} & \Phi_2(g_i^{bc})
        \end{bmatrix}u_{i},\\
        \Phi_1:=&
        \begin{bmatrix}
            I_3 & 0_3 \\
            O_3 & \mathrm{e}_3
        \end{bmatrix}\in\mathbb{R}^{6\times4},\notag\\
        \Phi_2(g_i^{bc}) :=&
            \begin{bmatrix} 0_3 & 0_3 \\
            R_x^\top(\psi_i^\mathrm{r})\mathrm{e}_2 & \mathrm{e}_1 \end{bmatrix}\in\mathbb{R}^{6\times2},\notag
    \end{align}
    where $R_x(\cdot)$ denotes a rotation matrix about the $x$-axis.
Using the velocity allocation (\ref{eqn:body_cam_vel}) and (\ref{eqn:jacobian}), the camera velocity $V_i$ can be expressed as
\begin{align}
    V_{i}
    &= \begin{bmatrix}
        \mathrm{Ad}_{(g_i^{{b}{c}})^{-1}} & I_{6}
    \end{bmatrix}
    \begin{bmatrix}
            \Phi_1 & O_{6\times 2}\\
            O_{6\times 4} & \Phi_2(g_i^{bc})
        \end{bmatrix}u_{i}\notag\\
    &=: B_i(g_i^{{b}{c}})u_{i}.
    \label{eqn:vel_allocation}
\end{align}

We next introduce the average frames of the cameras and the bodies.
Let $\Sigma^{\bar{c}}$ denote the frame whose pose is the average
camera pose $\bar{g}$.
Similarly, let $\Sigma^{\bar{b}}$ denote the frame whose pose
$g^{\bar{b}} \in SE(3)$ is the average of the body poses
$g_i^{wb}$, $i \in \mathcal{N}$, defined in the same manner as $\bar{g}$.
The relative pose of $\Sigma^{\bar{c}}$ with respect to $\Sigma^{\bar{b}}$
is then obtained as
$g^{\bar{b}\bar{c}} = (g^{\bar{b}})^{-1} \bar{g}$.
The human operator provides the manual command
    \begin{align*}
        u_{\mathrm{h}} =&
        \begin{bmatrix}
        (v_{\mathrm{h}})^\top\ (\omega_\mathrm{h})_z\ \dot{\psi}_{\mathrm{h}}^\mathrm{t}\ \dot{\psi}_{\mathrm{h}}^\mathrm{r}
        \end{bmatrix}^\top\in\mathbb{R}^6,
    \end{align*} 
which is linked with $V_\mathrm{h}$ in the same manner as (\ref{eqn:vel_allocation}):
\begin{align*}
    V_{\mathrm{h}}
    &= \begin{bmatrix}
        \mathrm{Ad}_{(g^{\bar{b}\bar{c}})^{-1}} & I_{6}
    \end{bmatrix}
    \begin{bmatrix}
            \Phi_1 & O_{6\times 2}\\
            O_{6\times 4} & \Phi_2(g^{\bar{b}\bar{c}})
        \end{bmatrix}u_{\mathrm{h}}\\
    &=: B_\mathrm{h}(g^{\bar{b}\bar{c}})u_{\mathrm{h}}.
\end{align*}
The resulting $V_\mathrm{h}$ is then converted into $V_{\mathrm{h}i}$
by (\ref{eqn:command_distribution}).
Accordingly, the velocity input $u_{\mathrm{h}i}$ that reflects the manual
command $u_\mathrm{h}$ is computed as
\begin{align}
    u_{\mathrm{h}i} = B_i^{-1}(g_i^{bc})\, V_{\mathrm{h}i}
    \qquad \forall i \in \mathcal{N}.
    \label{eqn:uh_allocation}
\end{align}
Here, $B_i(g_i^{bc})$ is nonsingular as long as the tilt angle
$\psi_i^\mathrm{t}$ stays away from $\pm\pi/2$, which is ensured by
choosing its admissible interval.

To achieve efficient coverage of the target region by the cameras equipped with drones, 
we impose the following constraints on the input.

\textbf{Coverage control constraint:}
For angle-aware coverage control, we discretize the environment into
$m$ observation points, indexed by
$j \in \mathcal{M} := \{1, 2, \dots, m\}$.
As in \cite{Monden:2026}, each observation point is assigned an importance index $\phi_j\in[0,\,1]$, which represents
how intensively the point should be observed, and the objective
function for coverage is defined as
$J := \sum_{j\in\mathcal{M}} \phi_j/m$.
To decrease this objective function efficiently, we adopt the constraint proposed
in~\cite{Monden:2026}:
\begin{align*}
    b_i^\mathrm{cov} V_i \geq c_i^\mathrm{cov}
    \qquad \forall i \in \mathcal{N},
\end{align*}
where $b_i^\mathrm{cov} = \xi_{1i}(g_i) \in \mathbb{R}^{1\times 6}$
and $c_i^\mathrm{cov} = -\xi_{2i}(g_i) \in \mathbb{R}$, with
$\xi_{1i}$ and $\xi_{2i}$ given in (7) of~\cite{Monden:2026}.
This constraint ensures that $J$ decreases at least exponentially with the prescribed
rate $\gamma > 0$, so that the observation points are covered
efficiently according to their importance.
The importance indices $\phi_j$ were updated in the same manner as
in~\cite{Monden:2026}, and the parameters involved in
$b_i^\mathrm{cov}$ and $c_i^\mathrm{cov}$ were set to the same values as therein.

\textbf{Inter-robot collision avoidance constraint:}
Following~\citep{Ames:2017}, we introduce the control
barrier function (CBF) to avoid collisions between drones:
\begin{align*}
    h_{i}^\mathrm{col}(p_i^{wb}) := \|p_i^{wb}-p_{i,\mathrm{nn}}^{wb}\|^2 - (2r^{\mathrm{col}})^2 \qquad
    \forall i\in\mathcal{N},
\end{align*}
where $p_{i,\mathrm{nn}}^{wb}$ denotes the position of the nearest neighbor to drone $i$, 
and $r^{\mathrm{col}}>0$ is the safety radius.
This yields the constraint
\begin{align*}
    &b_{i}^\mathrm{col}V_{i}
    \geq -\alpha_1(h_{i}^\mathrm{col})\qquad \forall i\in\mathcal{N},\\
    &b_{i}^\mathrm{col}:=\begin{bmatrix} 
    \dfrac{\partial h^\mathrm{col}_{i}}{\partial p_i^{wb}} R_i^{wb} & 
    {0}_{3}^\top 
    \end{bmatrix} 
    \mathrm{Ad}_{g_i^{{b}{c}}},
\end{align*}
where $\alpha_1(\cdot)$ is the extended class-$\mathcal{K}$ function \citep{Ames:2017}.

\textbf{Workspace boundary constraint:}
To avoid collisions with the workspace boundary 
\begin{align*}
    [x_{\mathrm{min}}, x_{\mathrm{max}}] \times [y_{\mathrm{min}}, y_{\mathrm{max}}] \times [z_{\mathrm{min}}, z_{\mathrm{max}}],
\end{align*}
we introduce the following CBF:
\begin{align*}
    h_{i}^{\mathrm{ws}}(p_i^{wb}):=&
    \begin{bmatrix}
    p_i^{wb} - p_{\min} \\
    p_{\max} - p_i^{wb}
    \end{bmatrix}
    \qquad \forall i\in\mathcal{N},\\
    p_{\min}=&
    \begin{bmatrix}
    x_{\min}&y_{\min}&z_{\min}
    \end{bmatrix}^\top,\\
    p_{\max}=&
    \begin{bmatrix}
    x_{\max}&y_{\max}&z_{\max}
    \end{bmatrix}^\top,
\end{align*}
with the corresponding constraint 
\begin{align*}
    &b_{i}^\mathrm{ws}V_{i}
    \geq -\alpha_2(h_{i}^\mathrm{ws})\qquad \forall i\in\mathcal{N},\\
    &b_{i}^\mathrm{ws}:=\begin{bmatrix} 
    \dfrac{\partial h^\mathrm{ws}_{i}}{\partial p_i^{wb}} R_i^{wb} & 
    O_{6\times3} 
    \end{bmatrix} 
    \mathrm{Ad}_{g_i^{{b}{c}}},
\end{align*} 
where $\alpha_2(\cdot)$ is the extended class-$\mathcal{K}$ function.

\textbf{Joint angle constraint:}
The tilt and roll joints of the gimbal have limited ranges of motion.
We therefore require the angles $\psi_i^\mathrm{t}$ and $\psi_i^\mathrm{r}$
to stay within the admissible intervals
$\psi_i^\mathrm{x} \in [\psi_{i,\mathrm{min}}^\mathrm{x},\ \psi_{i,\mathrm{max}}^\mathrm{x}]$,
$\mathrm{x} \in \{\mathrm{t}, \mathrm{r}\}$.
To encode this requirement, we define
\begin{align*}
    &h_{i\mathrm{x}}^\mathrm{ja}(\psi_i^\mathrm{x})
    = (\psi_{i,-}^\mathrm{x})^2 - (\psi_i^\mathrm{x} - \psi_{i,+}^\mathrm{x})^2
    \qquad \forall \mathrm{x} \in \{\mathrm{t}, \mathrm{r}\},\\
    &\psi_{i,-}^\mathrm{x} = \dfrac{\psi_{i,\mathrm{max}}^\mathrm{x} - \psi_{i,\mathrm{min}}^\mathrm{x}}{2},\quad
    \psi_{i,+}^\mathrm{x} = \dfrac{\psi_{i,\mathrm{max}}^\mathrm{x} + \psi_{i,\mathrm{min}}^\mathrm{x}}{2}.
\end{align*}
Since $h_i^\mathrm{ja}(\psi_i^\mathrm{x}) \geq 0$ holds if and only if
$\psi_i^\mathrm{x}$ lies within its admissible range,
the joint angle constraints are satisfied by imposing
\begin{align*}
    &b_{i\mathrm{x}}^\mathrm{ja}
    \dot{\psi}_i^\mathrm{x}\geq -\alpha_3(h_{i\mathrm{x}}^\mathrm{ja}),\quad
    b_{i\mathrm{x}}^\mathrm{ja}:=\frac{\partial h_{i\mathrm{x}}^\mathrm{ja}}{\partial \psi_i^\mathrm{x}}
    \qquad \forall \mathrm{x} \in \{\mathrm{t}, \mathrm{r}\},
\end{align*}
where $\alpha_3(\cdot)$ is the extended class-$\mathcal{K}$ function.
Note that $B_i(g_i^{bc})$ is nonsingular as long as the tilt angle
stays away from $\pm\pi/2$ in (\ref{eqn:uh_allocation}), 
which is ensured by choosing the admissible
interval of $\psi_i^\mathrm{t}$ accordingly.

\textbf{Input saturation constraint:}
We impose a constraint to ensure the input $u_i$ remains within its hardware limits, 
bounded by $u_{\min}$ and $u_{\max}$:
\begin{align*}
    u_{\min}\leq u_{\mathrm{h}i}+u_{\mathrm{a}i} \leq u_{\max}\qquad \forall i\in\mathcal{N}.
\end{align*}
\begin{figure*}[t]
    \centering
    \begin{minipage}[c]{0.48\textwidth}
        \centering
        \includegraphics[width=\linewidth]{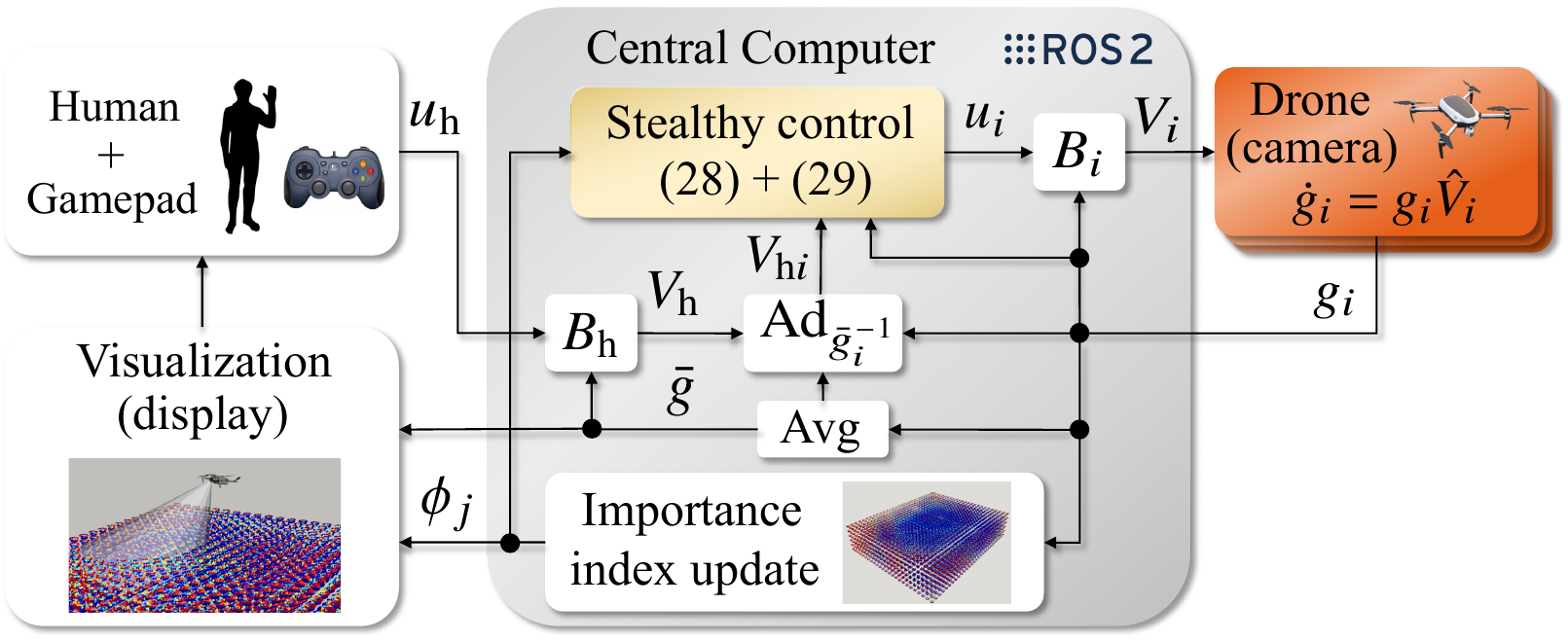}\\[7pt]
        \minifigcaption{fig:stealth_sys_sim_coverage}{Schematic of the
    human-in-the-loop simulator, where drones are controlled by the
    proposed stealthy control.}
    \end{minipage}
    \hfill
    \begin{minipage}[c]{0.48\textwidth}
        \centering
        \minitabcaption{tab:constraint_parameters}{Parameters for the
    coverage control simulation}\\[1mm]
        \vspace{1mm}
        \begin{tabular}{ll}
            \hline\hline
            $\gamma$ & $0.005$ \\
            $r^\mathrm{col}$ & $0.8\,\mathrm{m}$ \\
            $p_{\min}$ & $[-1.2\ \ {-1.5}\ \ 0]^\top\,\mathrm{m}$ \\
            $p_{\max}$ & $[1.3\ \ 1.5\ \ 2]^\top\,\mathrm{m}$ \\
            $\psi_{\min}^\mathrm{t},\ \psi_{\max}^\mathrm{t}$ & $0,\ 5\pi/12\,\mathrm{rad}$ \\
            $\psi_{\min}^\mathrm{r},\ \psi_{\max}^\mathrm{r}$ & $-\pi/2,\ \pi/2\,\mathrm{rad}$ \\
            $u_{\min}$ & $-[0.3\ \ 0.3\ \ 0.3\ \ 0.5\ \ 0.4\ \ 0.4]^\top$ \\
            $u_{\max}$ & $-u_{\min}$ \\
            $\epsilon_\lambda$ & $4\times10^{-8}$ \\
            \hline
        \end{tabular}
    \end{minipage}

    \vspace{4mm}

    \includegraphics[width=0.9\textwidth]{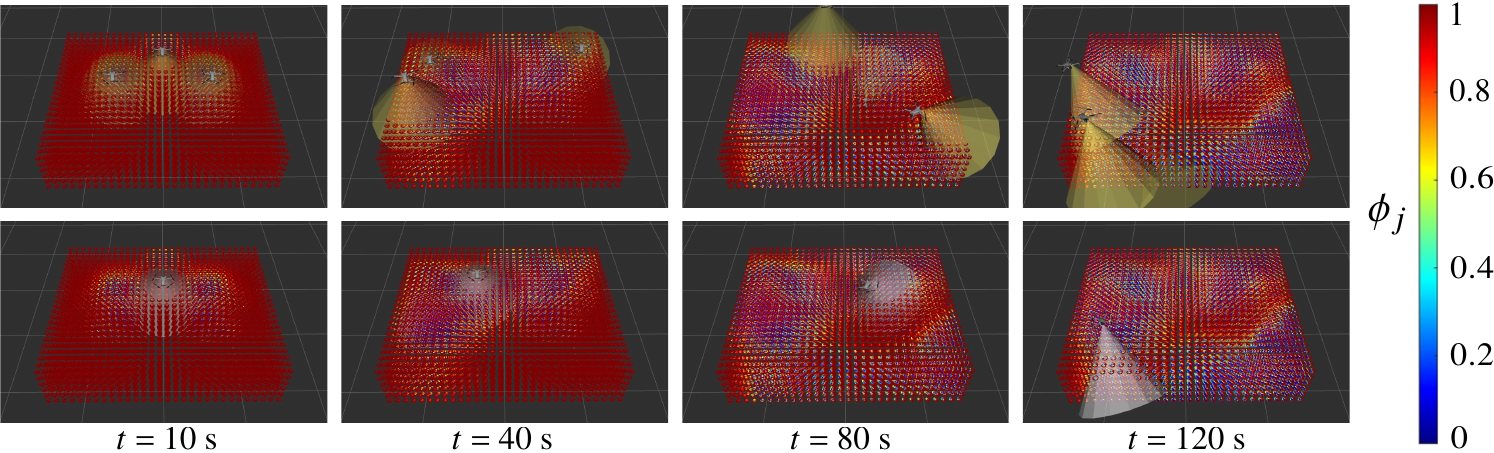}
    \caption{Simulation snapshots of the proposed stealthy control with
    three drones, where the coverage constraint ensures that the objective
    function $J$ decreases at least exponentially with the prescribed rate $\gamma$.
    The top row shows the three drones, and the bottom row shows the
    average, which the human operator perceives and navigates.}
    \label{fig:coverage_snap}
\end{figure*}
Based on the notion of constraint-based control \citep{Magnus:2021}, 
we formulate angle-aware coverage control for rigid bodies, 
including stealthy control for human navigation, as follows:
\begin{align}
({u}_\mathrm{a}^*,\ \lambda^*)&=
\mathop{\mathrm{arg\,min}}_{{u_\mathrm{a}},\ \lambda}
  \|{u_\mathrm{a}}\|^2 + \epsilon_\lambda\|\lambda\|^2 \notag\\
\mathrm{s.t.}\ 
&V_{\mathrm{a}}=A(g)B(g^{{b}{c}}){u}_{\mathrm{a}},\notag\\
& b^\mathrm{cov}\,(V_{\mathrm{h}}^\prime + V_{\mathrm{a}})\geq c^\mathrm{cov}+\lambda,\notag\\
& b^\mathrm{col}\,(V_\mathrm{h}^\prime + V_\mathrm{a})\geq c^\mathrm{col},\notag\\
& b^\mathrm{ws}\,(V_\mathrm{h}^\prime + V_\mathrm{a})\geq c^\mathrm{ws},\notag\\
& b_{i\mathrm{x}}^\mathrm{ja} \dot{\psi}_i^\mathrm{x}\geq -\alpha_3(h_{i\mathrm{x}}^\mathrm{ja})
    \qquad \forall \mathrm{x} \in \{\mathrm{t}, \mathrm{r}\},&&\forall i\in\mathcal{N},\notag\\
& u_{\min}\leq u_{\mathrm{h}i}+u_{\mathrm{a}i} \leq u_{\max}&&\forall i\in\mathcal{N},
\end{align}
where
\begin{align*}
    &u_\mathrm{a}=\begin{bmatrix}u_{\mathrm{a}1}^\top & u_{\mathrm{a}2}^\top & \cdots & u_{\mathrm{a}n}^\top\end{bmatrix}^\top\in\mathbb{R}^{6n},\\
    &B(g^{{b}{c}})=\begin{bmatrix}
    B_1(g_1^{{b}{c}}) & B_2(g_2^{{b}{c}}) & \cdots & B_n(g_n^{{b}{c}})
    \end{bmatrix},\notag\\
    &V_{\mathrm{h}}^\prime=\begin{bmatrix}V_{\mathrm{h}1}^\top & V_{\mathrm{h}2}^\top & \cdots & V_{\mathrm{h}n}^\top\end{bmatrix}^\top\in\mathbb{R}^{6n},\\
    &b^\mathrm{cov}=\begin{bmatrix}b_{1}^\mathrm{cov}&  b_{2}^\mathrm{cov}& \cdots & b_{n}^\mathrm{cov}\end{bmatrix},\\
    &c^\mathrm{cov}=\begin{bmatrix}c_i^\mathrm{cov}&  c_2^\mathrm{cov}& \cdots & c_n^\mathrm{cov}\end{bmatrix}^\top,\\
    &b^\mathrm{col}=\begin{bmatrix}b_{1}^\mathrm{col} &  b_{2}^\mathrm{col} & \cdots & b_{n}^\mathrm{col}\end{bmatrix},\\
    &c^\mathrm{col} =\begin{bmatrix}-\alpha_1(h_{1}^\mathrm{col})&  -\alpha_1(h_{2}^\mathrm{col})& \cdots& -\alpha_1(h_{n}^\mathrm{col})\end{bmatrix}^\top,\\
    &b^\mathrm{ws}=\begin{bmatrix}b_{1}^\mathrm{ws}&  b_{2}^\mathrm{ws}& \cdots& b_{n}^\mathrm{ws}\end{bmatrix},\\
    &c^\mathrm{ws} =\begin{bmatrix}-\alpha_2(h_{1}^\mathrm{ws})&  -\alpha_2(h_{2}^\mathrm{ws})& \cdots& -\alpha_2(h_{n}^\mathrm{ws})\end{bmatrix}^\top.
\end{align*}
Here, $\lambda=[\lambda_1\,\lambda_2\,\cdots\,\lambda_n]^\top\in\mathbb{R}^{n}$, $\lambda_i\in\mathbb{R},\, \forall i\in\mathcal{N}$ are slack variables, 
and $\epsilon_\lambda > 0$ is a weight that penalizes its magnitude. 
The system architecture is illustrated in Figure~\ref{fig:stealth_sys_sim_coverage}.

The manual command $u_\mathrm{h}$ is provided by the operator through
a gamepad at intervals of 20~s.
The left stick specifies $(v_\mathrm{h}^b)_x$ and $(v_\mathrm{h}^b)_y$, 
and the right stick specifies the gimbal angular
velocities $\dot{\psi}_\mathrm{h}^\mathrm{t}$ and
$\dot{\psi}_\mathrm{h}^\mathrm{r}$.
The $z$-axis velocity $(v_\mathrm{h}^b)_z$ is assigned to the L2 and R2
triggers, and the yaw rate $(\omega_\mathrm{h}^b)_z$ to the L1 and R1
buttons.
The manual command $u_\mathrm{h}$ is bounded as
$u_{\min}/2 \leq u_\mathrm{h} \leq u_{\max}/2$.
In addition, the gimbal angle constraints are also taken into account
for the average camera.
Let $\bar{\psi}^\mathrm{x}$, $\mathrm{x} \in \{\mathrm{t}, \mathrm{r}\}$,
denote the gimbal angles of the average camera, obtained from
$g^{\bar{b}\bar{c}}$.
If the manual command $u_\mathrm{h}$ would drive $\bar{p}$ outside $[p_{\min},\ p_{\max}]$
or $\bar{\psi}^\mathrm{x}$ outside $[\psi_{\min}^\mathrm{x},\ \psi_{\max}^\mathrm{x}]$, 
the corresponding input is set to zero.
This ensures that the average pose $\bar{g}$ driven by $u_\mathrm{h}$ 
remains consistent with the actual average of the cameras.

We built the simulation environment on Robot Operating System~2 (ROS~2).
The initial poses were set as $p^{wb}_i=0.6[\cos(2(i-1)/3\pi)\ \sin(2(i-1)/3\pi)\ 1]^\top$, $R^{wb}_i=I_{3}$, $\psi_i^\mathrm{t}=\pi/3$ and $\psi_i^\mathrm{r}=0$.
The extended class-$\mathcal{K}$ functions were chosen as
$\alpha_1(h_{i}^\mathrm{col})=h_{i}^\mathrm{col}$, 
$\alpha_2(h_{i}^{\mathrm{ws}}) = 5h_{i}^{\mathrm{ws}}$ and
$\alpha_3(h_{i\mathrm{x}}^\mathrm{ja})=3h_{i\mathrm{x}}^\mathrm{ja}$.
We set the other parameters as listed in Table~\ref{tab:constraint_parameters}.

\begin{figure}
    \begin{center}
        \includegraphics[width=0.95\columnwidth]{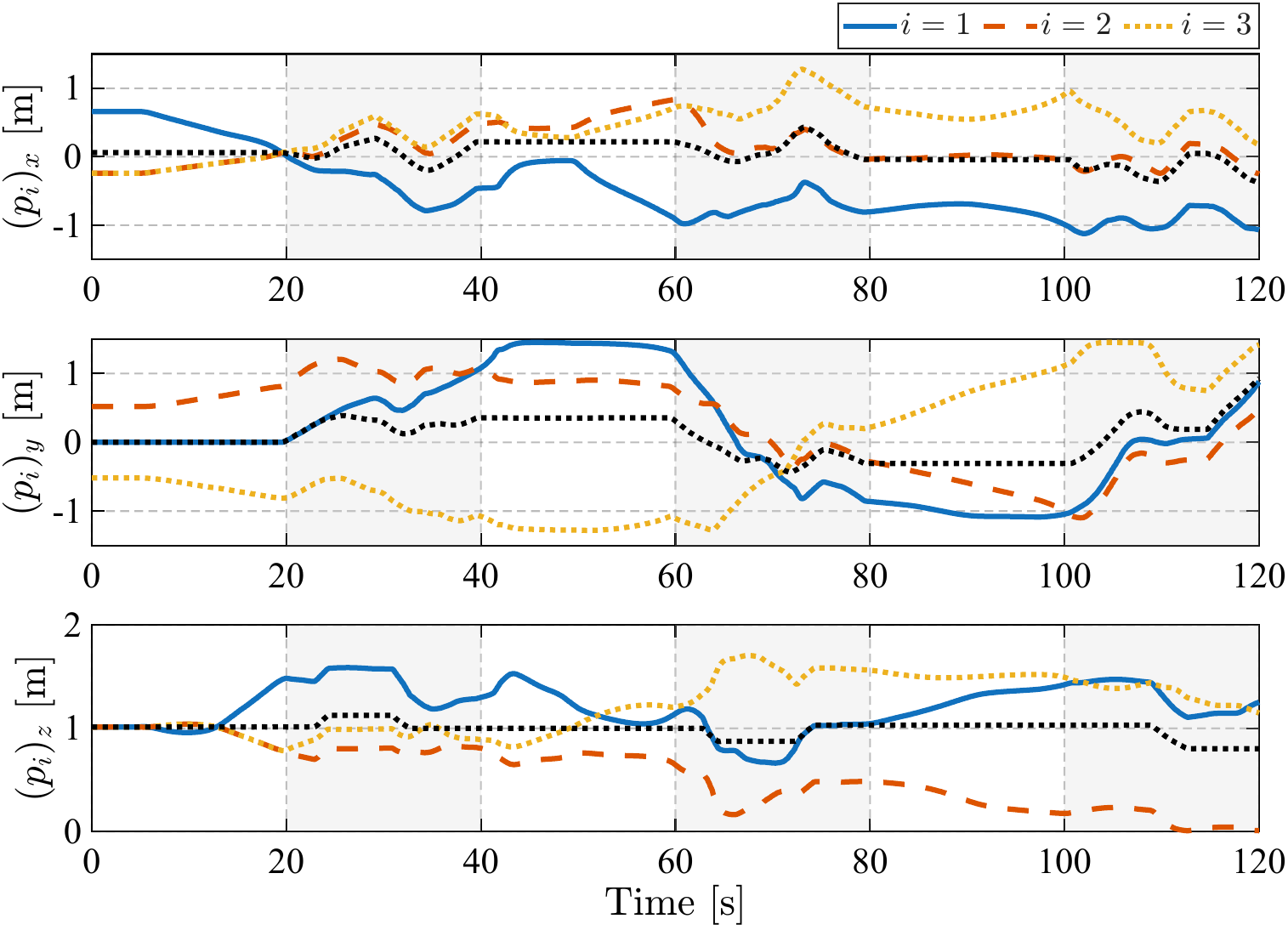}
        \caption{Time responses of the position of each camera and average $\bar{p}$ (black dashed).
        The gray shaded areas indicate the periods during which the human
        operator provided manual commands at intervals of 20~s.}
        \label{fig:camera_position}
    \end{center}
\end{figure}
\begin{figure}
    \begin{center}
        \includegraphics[width=0.95\columnwidth]{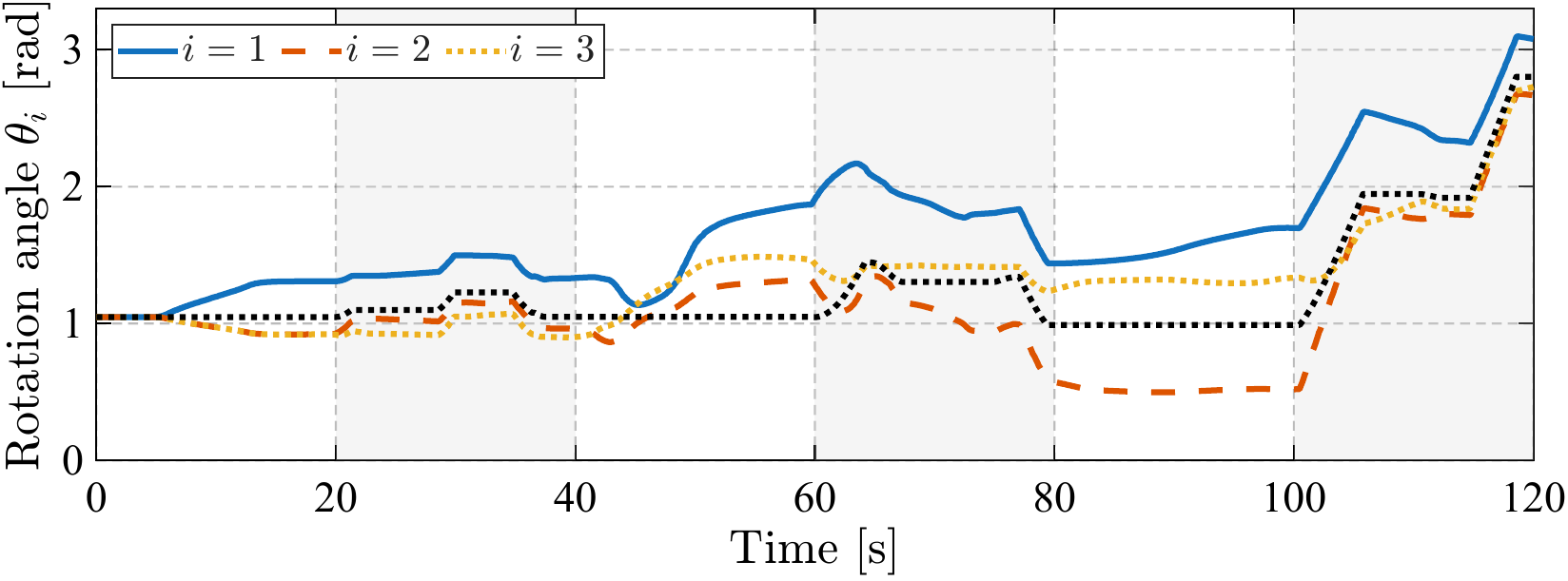}
        \caption{Time responses of the rotation angle of each camera and average $\bar{R}$
        (black dashed).}
        \label{fig:camera_rotation_angle}
    \end{center}
\end{figure}

\subsection{Results}
Figure~\ref{fig:coverage_snap} presents snapshots of the drones, the average
drone, and the importance index $\phi_j$ over time.
The individual drones move autonomously while
their average follows the manual command.
As a result, $\phi_j$ decreases over time in the regions observed by
the cameras, indicating that coverage is achieved without
the operator commanding each drone individually.
The operator can therefore focus on navigating the average pose of the cameras, 
leaving the detailed coverage motions to the drones.

\begin{figure}
    \begin{center}
        \includegraphics[width=\columnwidth]{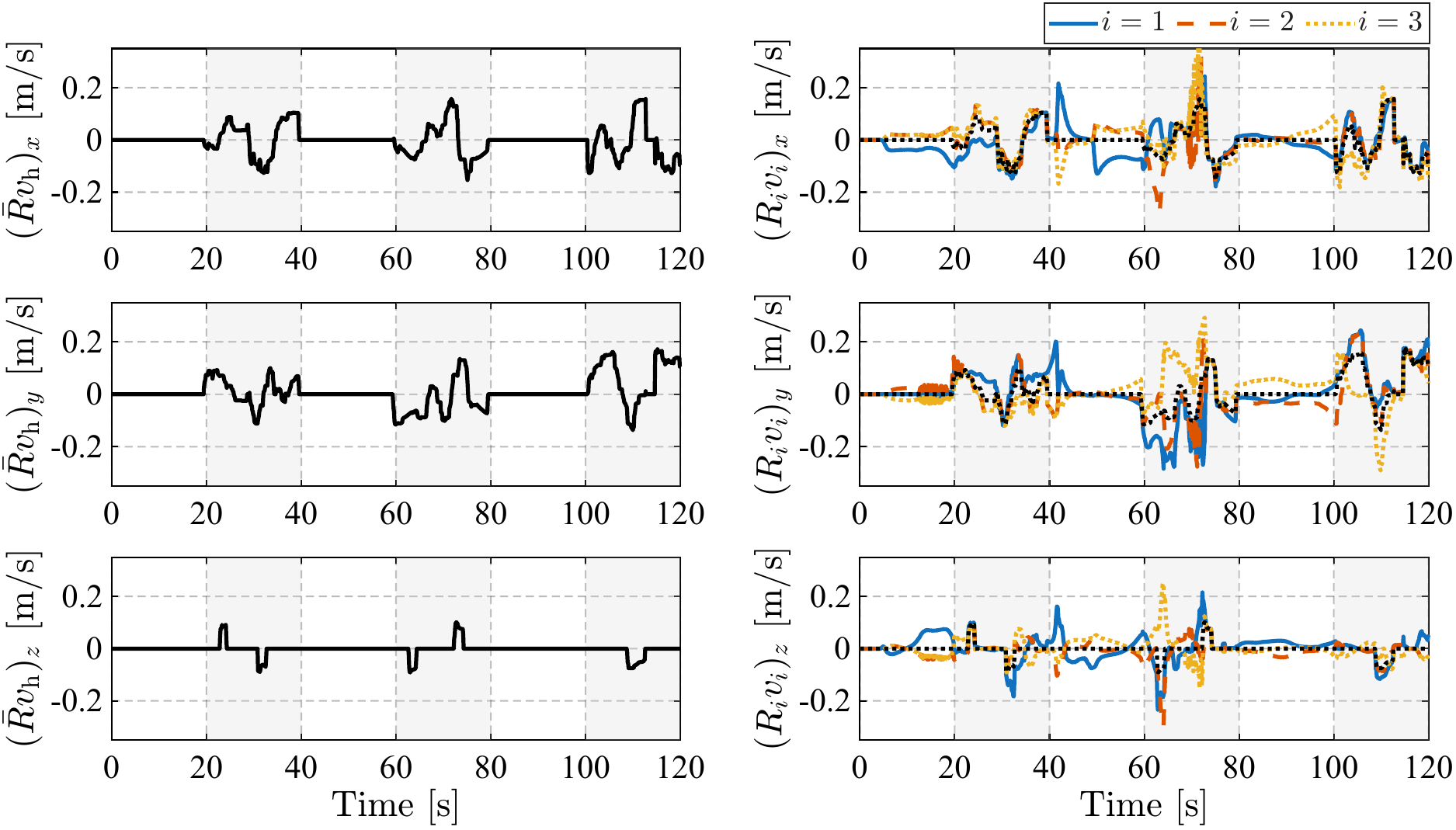}
        \caption{Time responses of the translational velocities. 
        The left column shows $\bar{R}v_{\mathrm{h}}$ in $\Sigma_w$.
        The right column shows each camera's velocity $R_iv_i$ along with its corresponding average (black dashed).}
        \label{fig:camera_velocity}
    \end{center}
\end{figure}

Figure~\ref{fig:camera_position} shows the time responses of the camera
positions and their average.
We observe that the average position remains constant whenever
the human operator gives no manual command, indicating that the
autonomous motions of the drones do not affect the average.
Fig.~\ref{fig:camera_rotation_angle} shows the time responses of
the rotation angles of the cameras and their average.
As with the positions, the average rotation angle remains unchanged
in the absence of the manual command.
Figure~\ref{fig:camera_velocity} shows the time responses of the translational
velocities of the cameras $R_iv_i$, expressed in $\Sigma_w$.
This result shows that the average of the velocities coincides with $\bar Rv_\mathrm{h}$,
demonstrating that stealthy control is achieved on $SE(3)$.

\begin{figure}
    \begin{center}
        \includegraphics[width=0.95\columnwidth]{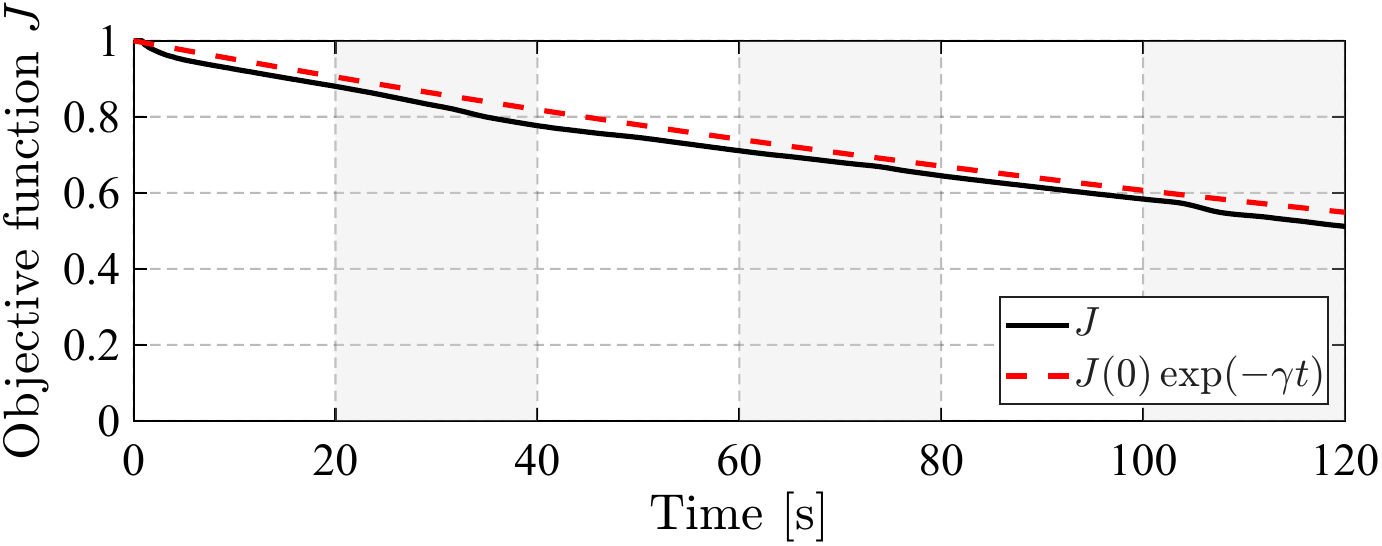}
        \caption{Time response of the objective function $J$.}
        \label{fig:obj_func_SE3}
    \end{center}
\end{figure}

Figure.~\ref{fig:obj_func_SE3} shows the time response of the
objective function $J$ for efficient coverage.
The black solid line represents the actual value, and the red
dashed line represents the case where $J$ decreases exponentially at the
prescribed rate $\gamma$.
Since $J$ stays below the red dashed line, 
$J$ decreases at least as fast as the prescribed rate.
Therefore, efficient coverage is achieved even under stealthy control, 
which means that imposing the condition for stealthy control does not 
compromise the coverage performance.


\section{Application 2: Obstacle avoidance}
\label{sec:application2}

In this section, we apply the
proposed framework to the navigation of unicycle-type robots on $SE(2)$ in an
environment with obstacles.
Since $SE(2)$ is the subgroup of $SE(3)$ describing planar motion, 
the framework applies directly by restricting the poses and velocity inputs
to $SE(2)$.
This application thus demonstrates the framework for ground robots
subject to nonholonomic constraints.

\subsection{Simulation setup}
We apply stealthy control to
unicycle-type robots ($n=4$) with control inputs given by the
translational and angular velocity $(v_i)_x$ and $(\omega_i)_z$, respectively. 
The human operator navigates the average pose,
while the robots autonomously avoid $l$ obstacles, indexed by
$k \in \mathcal{L} = \{1, 2, \ldots, l\}$.
Here, we consider $l = 2$ obstacles.

\begin{figure}
    \begin{center}
        \begin{subfigure}[b]{0.4\columnwidth}
            \centering
            \includegraphics[width=\linewidth]{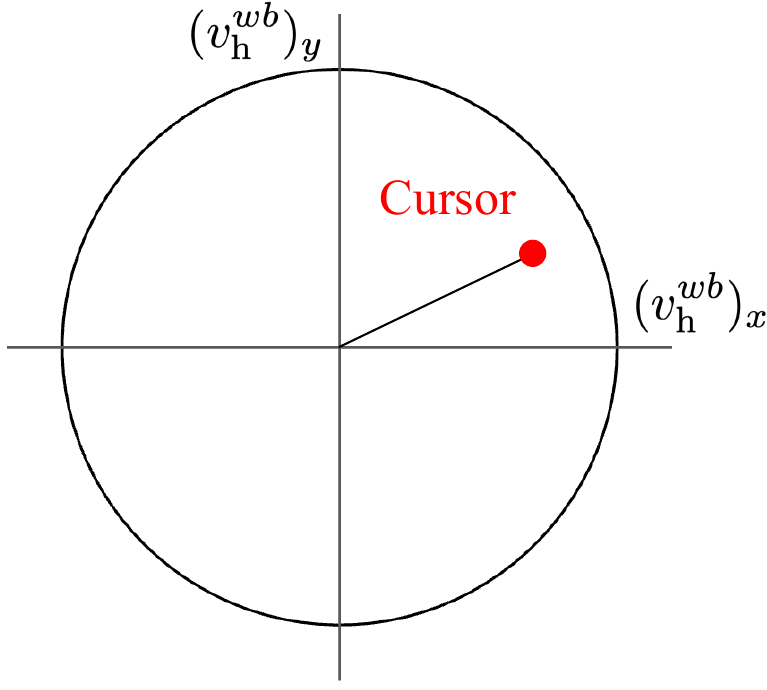}
            \caption{Controller display}
            \label{fig:controller_screen}
        \end{subfigure}
        \hfill
        \begin{subfigure}[b]{0.4\columnwidth}
            \centering
            \includegraphics[width=\linewidth]{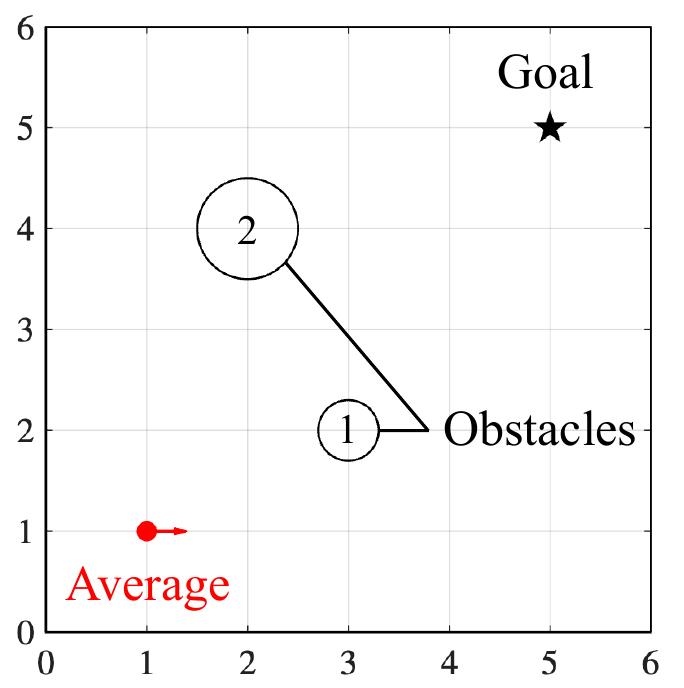}
            \caption{Feedback display}
            \label{fig:visual_feedback}
        \end{subfigure}
        \caption{Controller and feedback displays used by the human operator. 
        The human moves the cursor within the display to generate
        velocity commands $(v_\mathrm{h}^{wb})_x$ and $(v_\mathrm{h}^{wb})_y$,
        obtained from the cursor's horizontal and vertical displacement from the display center.}
        \label{fig:controller_screen_combined}
    \end{center}
\end{figure}

The manual commands $(v_{\mathrm{h}}^{wb})_x$ and $(v_{\mathrm{h}}^{wb})_y$ are given in the world frame $\Sigma_w$.
In this simulation, a human operator generates velocity commands $(v_\mathrm{h}^{wb})_x$ and $(v_\mathrm{h}^{wb})_y$ using a mouse on the controller screen shown in Figure~\ref{fig:controller_screen}.
The operator visually perceives the average pose as illustrated in Figure~\ref{fig:visual_feedback}, 
and navigates the average pose toward the target position (star) while avoiding obstacles.
These velocity inputs are then converted into the corresponding body velocities $(v_\mathrm{h})_x$ and $(\omega_\mathrm{h})_z$ utilizing look-ahead control as follows:
\begin{align}
    \begin{bmatrix}
        (v_\mathrm{h})_x \\ (\omega_\mathrm{h})_z
    \end{bmatrix}=
    \begin{bmatrix}
        \cos\bar\theta & -d^\mathrm{la}\sin\bar\theta \\
        \sin\bar\theta & d^\mathrm{la}\cos\bar\theta
    \end{bmatrix}^{-1}
    \begin{bmatrix}
        (v_\mathrm{h}^{wb})_x \\ (v_\mathrm{h}^{wb})_y
    \end{bmatrix},
    \label{eqn:command_trans}
\end{align}
where $\bar\theta$ denotes the yaw angle of the average attitude,
and $d^\mathrm{la}>0$ is the look-ahead distance. 
The horizontal and vertical positions of the mouse cursor on the
screen are mapped to the body velocities
$(v_\mathrm{h})_x$ and $(\omega_\mathrm{h})_z$ via \eqref{eqn:command_trans}.
These inputs are clamped such that $(v_{\mathrm h})_x,\ (\omega_{\mathrm h})_z\in[-0.5,\ 0.5]$.

The control goal is to achieve (\ref{eq:control_objective}) while satisfying the following constraints on the input, imposed for practical implementation.

\textbf{Obstacle avoidance constraint:}
To avoid collisions between the robots and the obstacles, we introduce
the following CBF for each pair of robot $i$ and obstacle $k$:
\begin{align*}
    h_{ik}^\mathrm{obs}(p_i,q_k) := \|p_i-q_k\|^2 - (r^{\mathrm{col}}+r_{k}^\mathrm{obs})^2\\
    \forall i\in\mathcal{N},\, \forall k\in\mathcal{L},
\end{align*}
where $r_{k}^\mathrm{obs}>0$ is the obstacle radius, and $q_k\in\mathbb{R}^3$ is the position of obstacle $k$.
This yields the constraint
\begin{align*}
    &b_{ik}^\mathrm{obs}V_{i}
    \geq -\alpha_4(h_{ik}^\mathrm{obs})\qquad \forall i\in\mathcal{N},\, \forall k\in\mathcal{L},\\
    &b_{ik}^\mathrm{obs}:=\begin{bmatrix}
    \dfrac{\partial h_{ik}^\mathrm{col}}{\partial p_i}&
    0_3^\top
    \end{bmatrix}
    \Phi_3(\theta_i),\\
    &\Phi_3(\theta_i):=
    \begin{bmatrix}
    \cos\theta_i & 0 & 0 & 0 & 0 & -d^{\mathrm{la}}\sin\theta_i\\
    \sin\theta_i & 0 & 0 & 0 & 0 &  d^{\mathrm{la}}\cos\theta_i\\
    \multicolumn{6}{c}{O_{4\times6}}
    \end{bmatrix},
\end{align*}
where $\alpha_4(\cdot)$ is the extended class-$\mathcal{K}$ function.

\textbf{Inter-robot collision avoidance constraint:}
To avoid collisions between robots, we employ the CBF
$h_i^\mathrm{col}$ as in Section~\ref{sec:application1},
where $b_i^\mathrm{col}$ and
the corresponding constraint are now given by
\begin{align*}
    &b_{i}^\mathrm{col}V_{i}
    \geq -\alpha_5(h_{i}^\mathrm{col})\qquad
    \forall i\in\mathcal{N},\\
    &b_{i}^\mathrm{col}:=\begin{bmatrix}
    \dfrac{\partial h_i^\mathrm{col}}{\partial p_i}&
    0_3^\top
    \end{bmatrix}
    \Phi_3(\theta_i),
\end{align*}
where $\alpha_5(\cdot)$ is the extended class-$\mathcal{K}$ function.

\textbf{Input saturation constraint:} 
We impose a constraint to ensure the input $V_{i}$ remains within its velocity limits, 
bounded by $V_{\min}$ and $V_{\max}$ as
\begin{align*}
    V_{\min}\leq V_{\mathrm{h}i} + V_{\mathrm{a}i} \leq V_{\max} \qquad \forall i\in\mathcal{N}.
\end{align*}

\begin{figure}
    \begin{center}
        \includegraphics[width=\columnwidth]{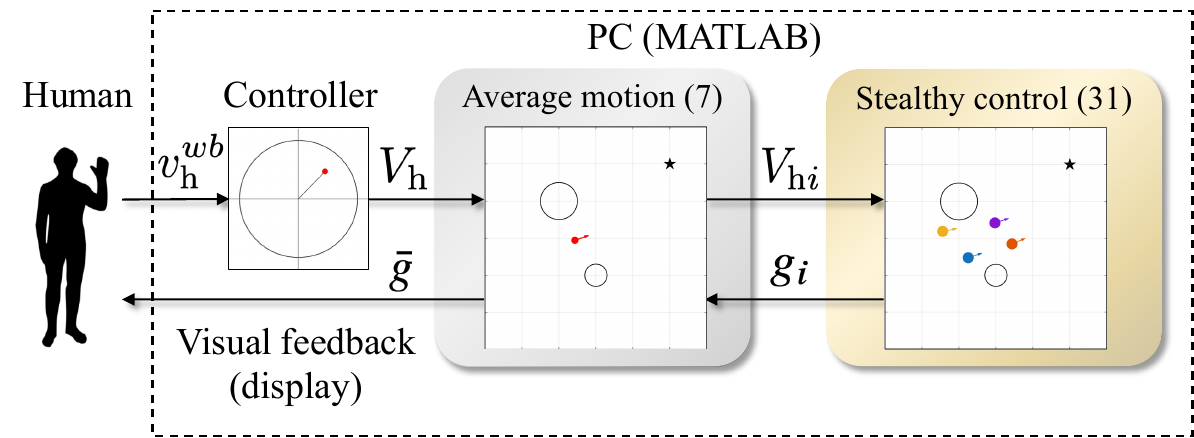}
        \caption{Schematic of the human-in-the-loop simulator,
        where robots are controlled by the proposed stealthy control.}
        \label{fig:stealth_sys_sim2}
    \end{center}
\end{figure}

Based on the notion of constraint-based control \citep{Magnus:2021}, 
we formulate obstacle avoidance for rigid bodies, including stealthy control for human navigation, as follows:
\begin{align}
    (\tilde V_\mathrm{a}^*,\mu^*)     & = \underset{\tilde V_\mathrm{a},\, \mu}{\text{arg min}}\ \|A(g)\tilde V_\mathrm{a}\|^2 +\epsilon_\mu\|\mu\|^2\notag\\
    \text{s.t.}\  
    &V_\mathrm{a} = A(g)\tilde V_\mathrm{a}+\mu,\notag\\
    & b_k^\mathrm{obs}\,(V_\mathrm{h}^\prime + V_\mathrm{a})\geq c_k^\mathrm{obs} &&\forall k\in\mathcal{L},\notag\\
    & b^\mathrm{col}\,(V_\mathrm{h}^\prime + V_\mathrm{a})\geq c^\mathrm{col},\notag\\
    & V_{\min}\leq V_{\mathrm{h}i}+V_{\mathrm{a}i} \leq V_{\max}&&\forall i\in\mathcal{N},
    \label{eq:stealthy_coverage_control}
\end{align}
where
\begin{align*}
    b_k^\mathrm{obs}&=\begin{bmatrix}b_{1k}^\mathrm{obs}&  b_{2k}^\mathrm{obs}& \cdots& b_{nk}^\mathrm{obs}\end{bmatrix},\\
    c_k^\mathrm{obs} &=\begin{bmatrix}-\alpha_4(h_{1k}^\mathrm{obs})&  -\alpha_4(h_{2k}^\mathrm{obs})& \cdots& -\alpha_4(h_{nk}^\mathrm{obs})\end{bmatrix}^\top,\\
    b^\mathrm{col}&=\begin{bmatrix}b_{1}^\mathrm{col}&  b_{2}^\mathrm{col}& \cdots& b_{n}^\mathrm{col}\end{bmatrix},\\
    c^\mathrm{col} &=\begin{bmatrix}-\alpha_5(h_{1}^\mathrm{col})&  -\alpha_5(h_{2}^\mathrm{col})& \cdots& -\alpha_5(h_{n}^\mathrm{col})\end{bmatrix}^\top.
\end{align*}
Here, $\mu=[\mu_1^\top\,\mu_2^\top\,\cdots\,\mu_n^\top]^\top\in\mathbb{R}^{6n}$ is a slack variable with $\mu_i\in\mathbb{R}^{6},\, \forall i\in\mathcal{N}$, 
and $\epsilon_\mu > 0$ is a weight that penalizes its magnitude.
The condition for stealthy control in (\ref{eq:stealthy_coverage_control}) is enforced as a soft constraint through the slack variable $\mu$, 
whereas constraints such as collision avoidance and input saturation are imposed as hard constraints. 
Consequently, when these hard constraints become active, 
e.g., when rigid bodies approach one another or their control inputs reach saturation,
the optimization problem may have no solution that exactly satisfies the condition for stealthy control, 
and the resulting infeasibility is absorbed by the slack variable. 
In such situations, the average pose is no longer strictly invariant, 
and small deviations from the human's commanded motion may become perceptible to the operator. 
Figure~\ref{fig:stealth_sys_sim2} summarizes the overall system architecture.

We built the simulation environment in MATLAB (MathWorks).
We set the target of the average position as $p_r=[5\ \ 5\ \ 0]^\top$, 
and the target attitude as $R_{r}=\exp(\hat{\xi}_r)$, where $\xi_r=[0\ \ 0\ \ \pi/4]^\top$.
The initial positions of the robots were set as follows:
\begin{align*}
    p_1&=[0.5\ \ 0.5\ \ 0]^\top, & p_2&=[1.5\ \ 0.5\ \ 0]^\top,\\
    p_3&=[0.5\ \ 1.5\ \ 0]^\top, & p_4&=[1.5\ \ 1.5\ \ 0]^\top,
\end{align*}
with all initial angles set to $\theta_i = 0,\, \forall i\in\mathcal{N}$.
In this simulation, we set the initial positions of the obstacles as
\begin{align*}
    q_1&=[3.0\ \ 2.0\ \ 0]^\top, & q_2&=[4.0\ \ 3.0\ \ 0]^\top.
\end{align*}
The extended class-$\mathcal{K}$ functions were chosen as
$\alpha_4(h_{ik}^{\mathrm{obs}}) = h_{ik}^{\mathrm{obs}}$ and
$\alpha_5(h_{i}^\mathrm{col})=h_{i}^\mathrm{col}$,
and the other parameters were set as listed in Table~\ref{tab:constraint_parameters_sim2}.

\begin{table}[t]
    \centering
    \caption{Parameters for the obstacle avoidance simulation}
    \label{tab:constraint_parameters_sim2}
    \small
    \setlength{\tabcolsep}{4pt}
    \begin{tabular}{ll|ll}
        \hline\hline
        $d^\mathrm{la}$ & $0.3\,\mathrm{m}$ &
        $r^\mathrm{col}$ & $0.15\,\mathrm{m}$ \\
        $r_1^\mathrm{obs}$ & $0.3\,\mathrm{m}$ &
        $r_2^\mathrm{obs}$ & $0.5\,\mathrm{m}$ \\
        $V_{\min}$ & $-[1\ \ 0\ \ 0\ \ 0\ \ 0\ \ 1]^\top$ &
        $V_{\max}$ & $-V_{\min}$ \\
        $\epsilon_\mu$ & $10^{4}$ & & \\
        \hline
    \end{tabular}
\end{table}

\begin{figure}
    \centering
    \begin{subfigure}{0.32\columnwidth}
        \centering
        \includegraphics[width=\columnwidth]{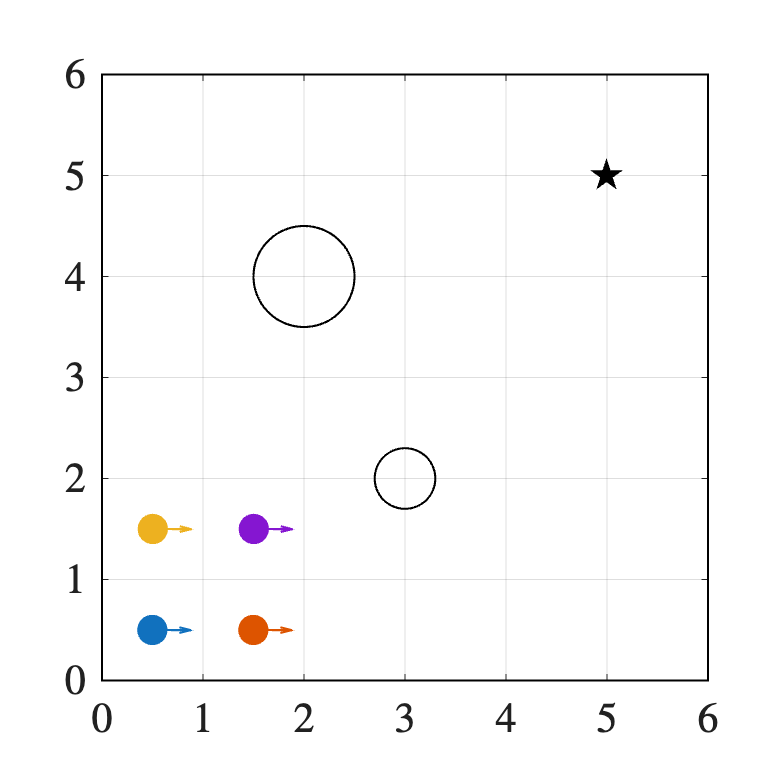}
        \subcaption{$t = 0$ s}
    \end{subfigure}
    \begin{subfigure}{0.32\columnwidth}
        \centering
        \includegraphics[width=\columnwidth]{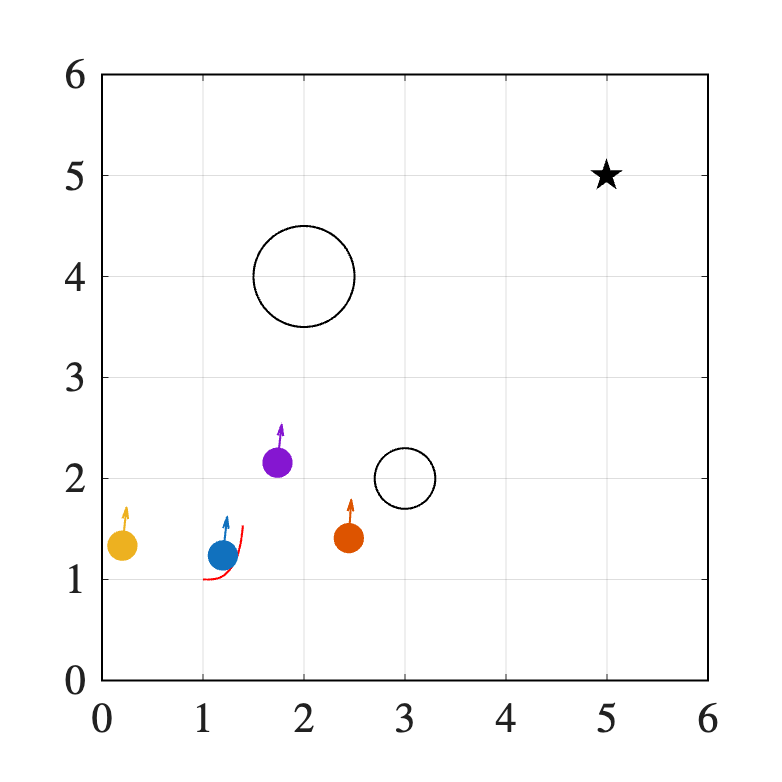}
        \subcaption{$t = 4$ s}
    \end{subfigure}
    \begin{subfigure}{0.32\columnwidth}
        \centering
        \includegraphics[width=\columnwidth]{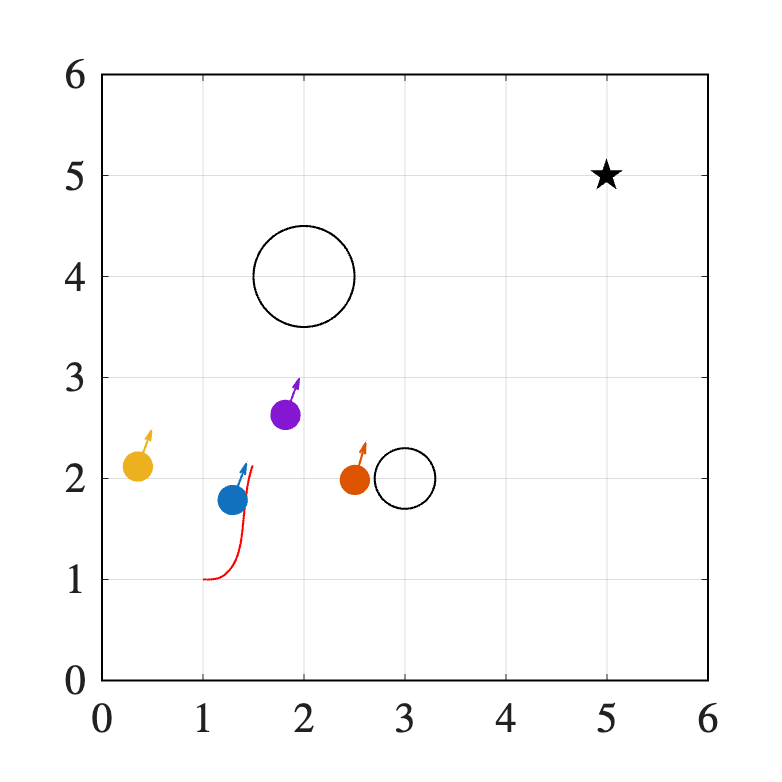}
        \subcaption{$t = 6$ s}
    \end{subfigure}
    \begin{subfigure}{0.32\columnwidth}
        \centering
        \includegraphics[width=\columnwidth]{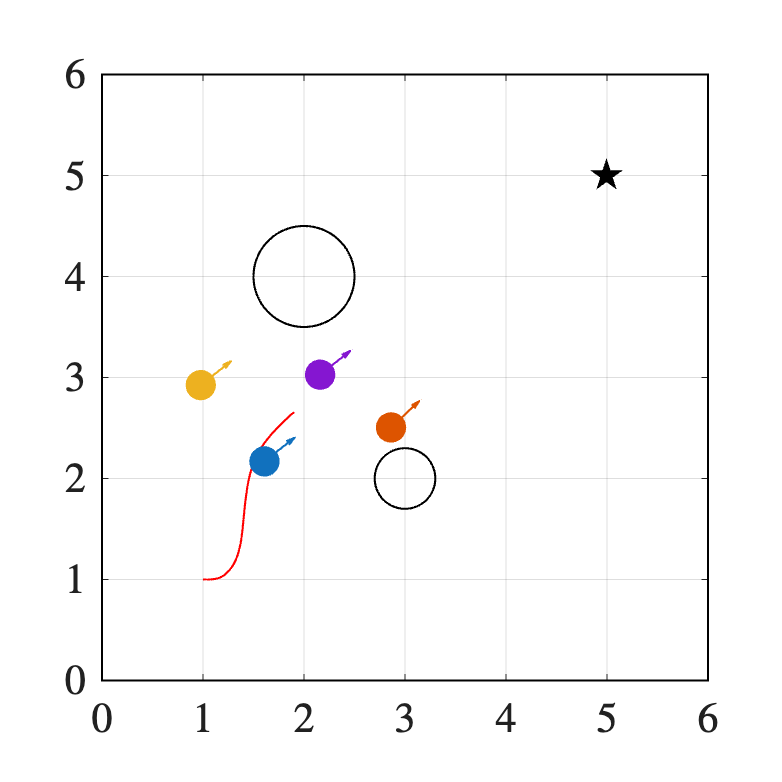}
        \subcaption{$t = 8$ s}
    \end{subfigure}
    \begin{subfigure}{0.32\columnwidth}
        \centering
        \includegraphics[width=\columnwidth]{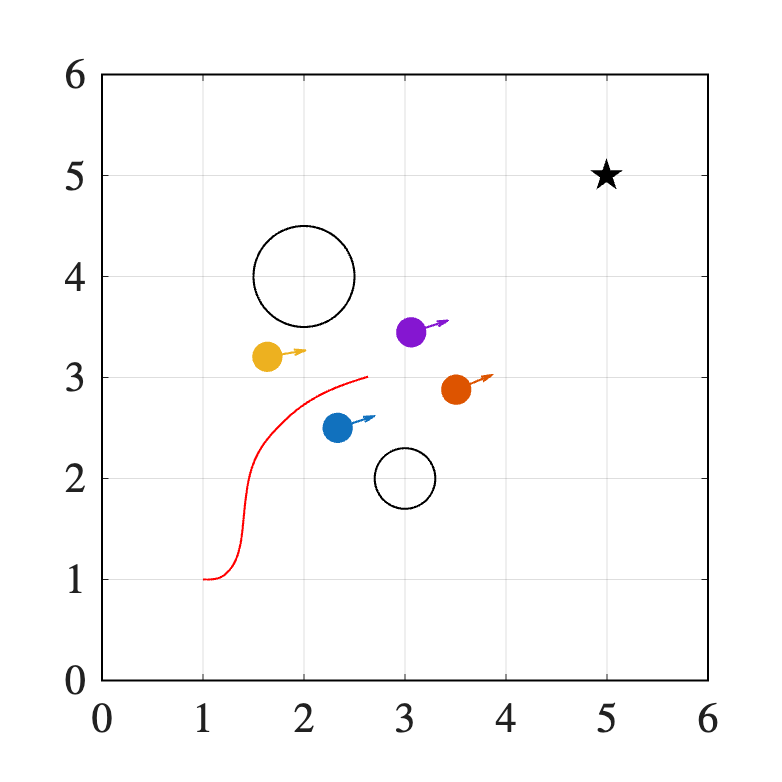}
        \subcaption{$t = 10$ s}
    \end{subfigure}
    \begin{subfigure}{0.32\columnwidth}
        \centering
        \includegraphics[width=\columnwidth]{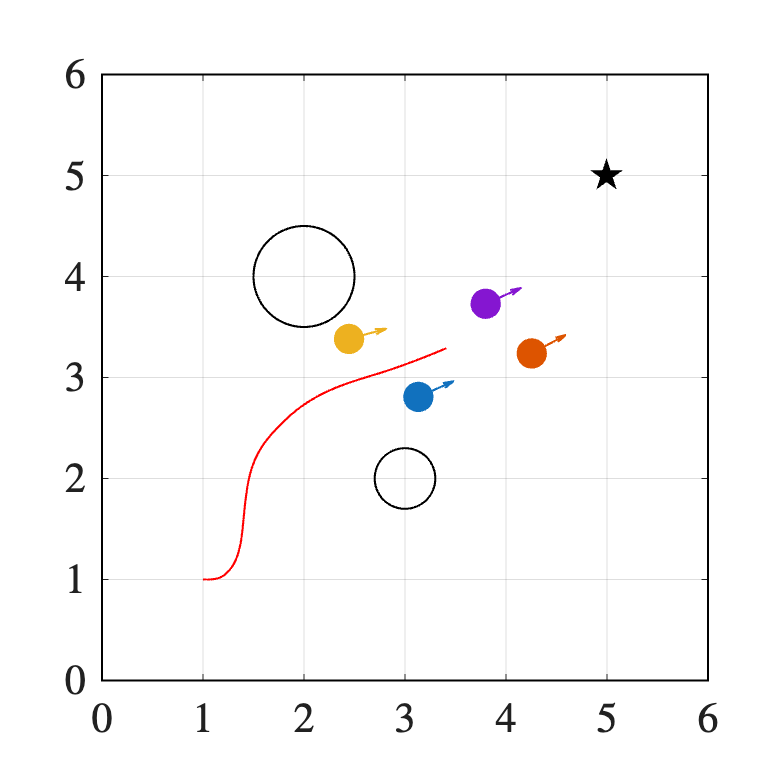}
        \subcaption{$t = 12$ s}
    \end{subfigure}
    \begin{subfigure}{0.32\columnwidth}
        \centering
        \includegraphics[width=\columnwidth]{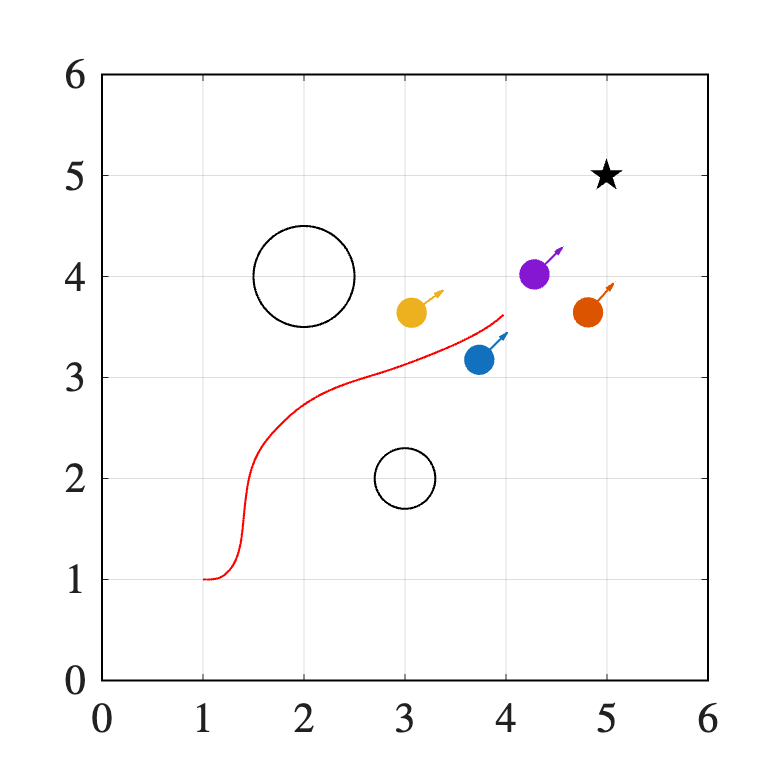}
        \subcaption{$t = 14$ s}
    \end{subfigure}
    \begin{subfigure}{0.32\columnwidth}
        \centering
        \includegraphics[width=\columnwidth]{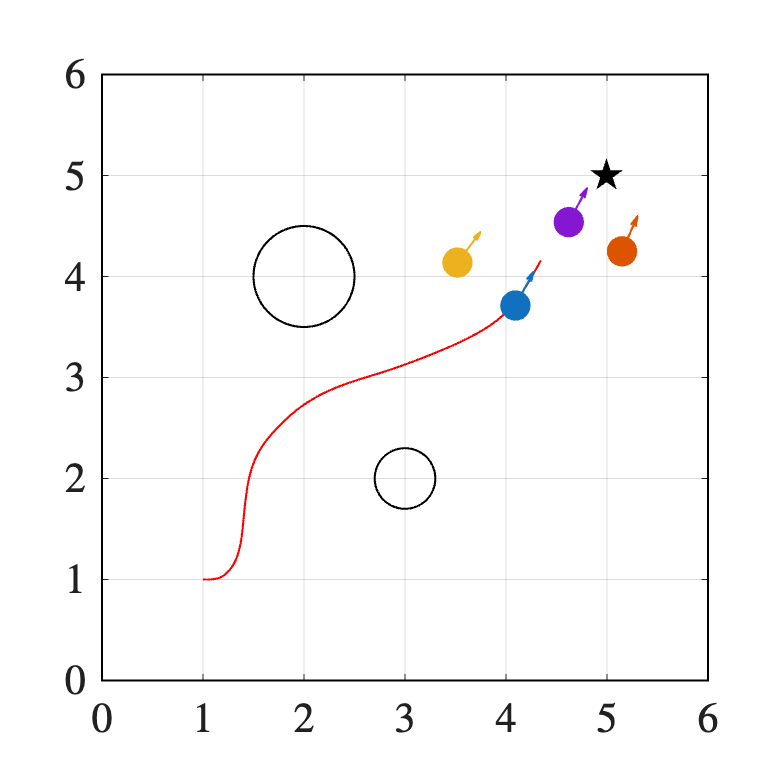}
        \subcaption{$t = 16$ s}
    \end{subfigure}
    \begin{subfigure}{0.32\columnwidth}
        \centering
        \includegraphics[width=\columnwidth]{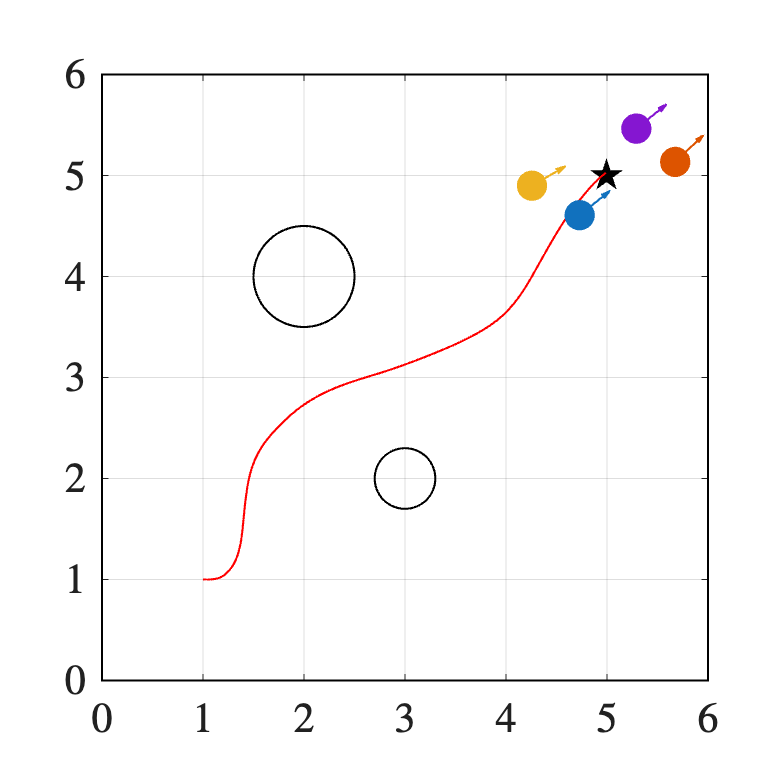}
        \subcaption{$t = 20$ s}
    \end{subfigure}
    \caption{Time evolution of the robots' positions, illustrating the stealthy behavior over time.
             The solid red line indicates the path of the average position.}
    \label{fig:path_vehicles}
\end{figure}

\subsection{Results}
Figure~\ref{fig:path_vehicles} shows the paths of the robots.
The human navigates the average pose to the target through the gap between the obstacles, 
and the robots pass through it accordingly.
We observe that collisions with obstacles, as well as collisions between robots, are successfully avoided.

\begin{figure}
    \begin{center}
        \includegraphics[width=\columnwidth]{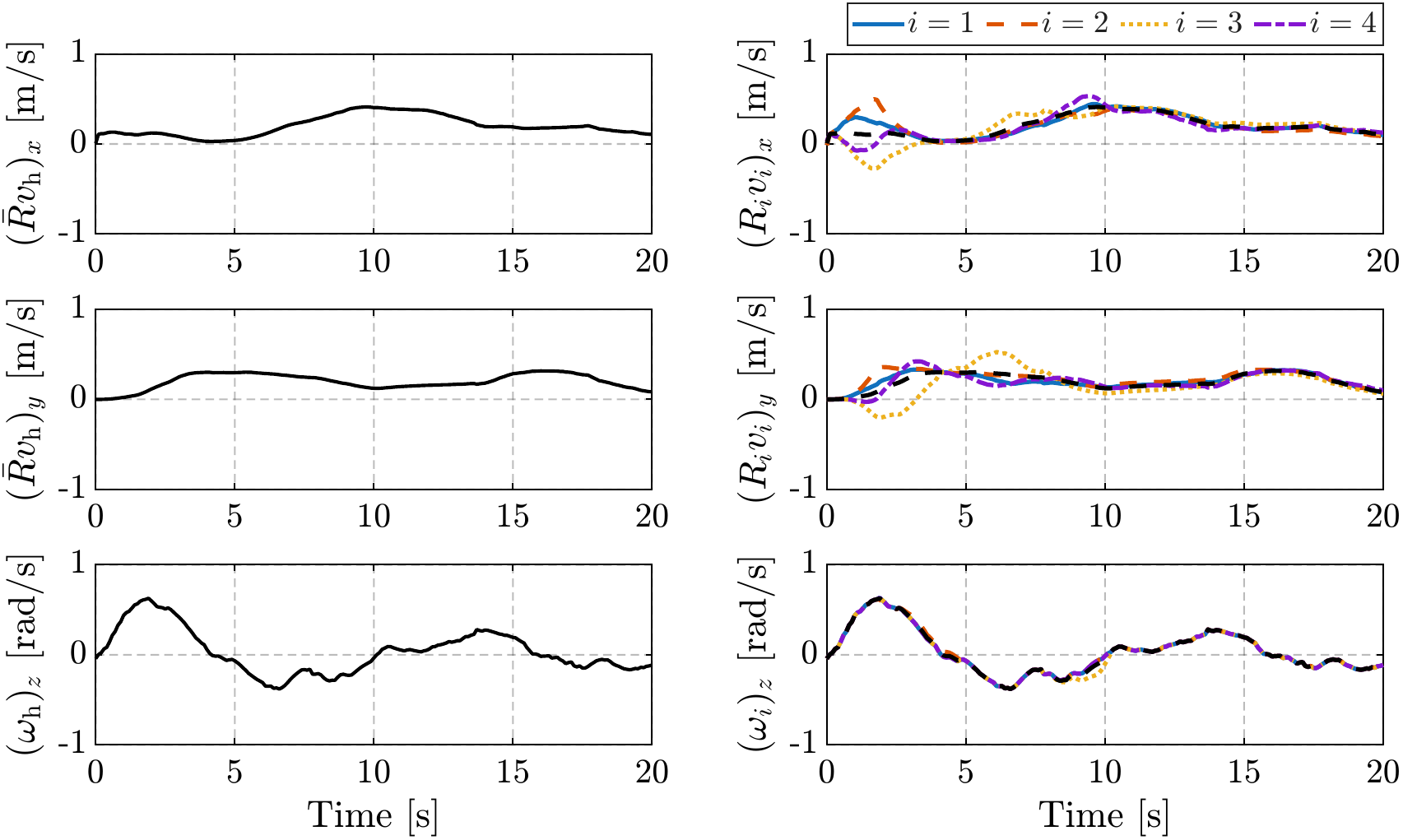}
        \caption{Time responses of the inputs. 
        The left column shows the human input $\bar{R}v_{\mathrm{h}}$ and $(\omega_{\mathrm{h}})_z$.
        The right column shows each robot's input $R_iv_i$ and $(\omega_i)_z$ along with their corresponding average (black dashed).}
        \label{fig:input_trj_SE2}
    \end{center}
\end{figure}

Figure~\ref{fig:input_trj_SE2} shows the time responses of the velocities.
The averages of $R_iv_i$ and $\omega_i$ (black dashed lines) coincide with $\bar{R}v_{\mathrm{h}}$ and $\omega_\mathrm{h}$ (black solid lines), respectively, demonstrating that stealthy control is achieved.

\begin{figure}
    \begin{center}
        \includegraphics[width=\columnwidth]{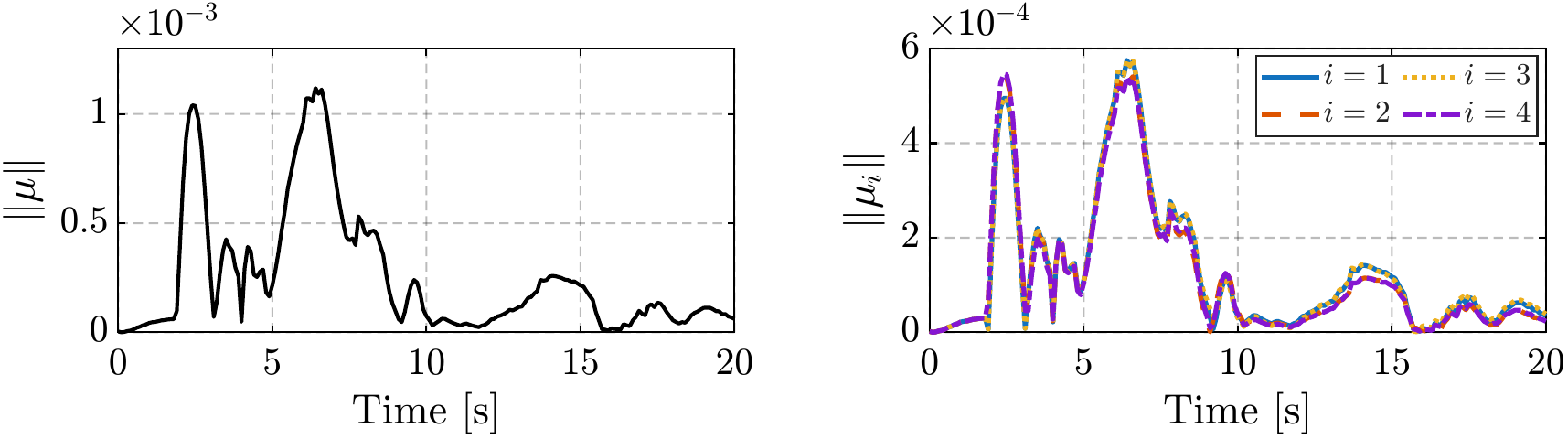}
        \caption{Time responses of the slack variables. 
        The left and right show the norm of the overall slack variable $\mu$ and of each robot's slack variable $\mu_i$, respectively.}
        \label{fig:slack_variable}
    \end{center}
\end{figure}

Figure~\ref{fig:slack_variable} shows the time responses of the slack variables.
We can see from this figure that the magnitude of each slack variable is significantly smaller than that of the input $V_i$, 
indicating that the condition for stealthy control is barely violated.
These results confirm that stealthy control is achieved on $SE(2)$, 
which implies its applicability to a wide variety of robotic systems.


\section{Conclusion}
\label{sec:conclusion}
This paper presented stealthy control, a semi-autonomous navigation framework for human-robot interaction in rigid-body networks on $SE(3)$. 
In stealthy control, the human operator commands the average pose, while the robots'  
autonomous motions are decoupled from this average motion. 
Building on this framework, we first extended the representation of the attitude from a heading direction vector, as in prior work, to a full orientation in $SO(3)$. 
We then unified this rotational representation with translational motion, 
formulating the pose comprehensively as a rigid-body motion in $SE(3)$.
The effectiveness of the proposed approach was demonstrated through
human-in-the-loop simulations.

Since the proposed stealthy control is expressed as a constraint on the control input, 
it is naturally compatible with other constraint-based controllers, 
such as those based on control barrier functions or control Lyapunov functions, 
which impose affine constraints on the input.
Thus, stealthy control can be achieved together with efficiency, safety and stability within a single quadratic program, 
without modifying the control architecture.

Future work will focus on extending the proposed framework from a kinematic to a dynamic formulation, 
for instance by explicitly accounting for external forces and disturbances acting on the robots. 
Another direction is to develop a distributed implementation, in which
each robot computes its input using information from its
neighbors while preserving stealthy control.
Finally, the framework could also be generalized beyond networks of rigid
bodies to other classes of systems, such as robotic manipulators,
where the kinematic structure differs fundamentally from that of a
rigid-body network.



\section*{Acknowledgment}
R. Terunuma acknowledges support from JST ASPIRE Program under Grant JPMJAP2402.

Claude Opus 5 \citep{Claude:2026}  was used solely for language editing and grammar correction during manuscript preparation. 
All scientific content, interpretations, and conclusions were produced and verified by the authors.

\bibliographystyle{elsarticle-num}

\bibliography{cas-refs}

\end{document}